%% file: main-arx.tex
\documentclass[letterpaper]{article} 
\usepackage[]{aaai2027}  
\usepackage[hyphens]{url}  
\usepackage{graphicx} 
\usepackage{natbib}  
\usepackage{caption} 
\usepackage{booktabs}

\usepackage{amsmath,amssymb,amsthm,mathtools}
\usepackage{subcaption}
\usepackage{enumitem}

\theoremstyle{plain}
\newtheorem{theorem}{Theorem}[section]
\newtheorem{proposition}[theorem]{Proposition}
\newtheorem{lemma}[theorem]{Lemma}
\newtheorem{corollary}[theorem]{Corollary}
\theoremstyle{definition}

\newtheorem{assumption}[theorem]{Assumption}
\theoremstyle{remark}
\newtheorem{remark}[theorem]{Remark}

\newcommand{\E}{\mathbb{E}}
\newcommand{\Prob}{\mathbb{P}}

\DeclareMathOperator*{\argmax}{arg\,max}
\newcommand{\pol}[1]{\pi_{#1}}          
\newcommand{\polref}[1]{\pi^{\mathrm{ref}}_{#1}}
\newcommand{\rew}{R}                     
\newcommand{\marg}[1]{\bar{A}_{#1}}      
\newcommand{\dsetJ}{\mathcal{D}_{\mathrm{J}}}
\newcommand{\dsetCF}{\mathcal{D}_{\mathrm{CF}}}
\newcommand{\dsetM}{\mathcal{D}_{\mathrm{M}}}
\newcommand{\logratio}[1]{\Delta_{#1}}   
\newcommand{\bt}{\sigma}                 

\title{Learning from Team Preferences without Seeing Teammates:\\Marginal DPO for LLM Teams}
\author {
	Zeyu Liang\textsuperscript{\rm 1},
	Hongliang Liang\textsuperscript{\rm 2}\corresponding
}
\affiliations {
	\textsuperscript{\rm 1}Northeastern University\\
	\textsuperscript{\rm 2}Beijing University of Posts and Telecommunications\\
	liang.zey@northeastern.edu, hliang@bupt.edu.cn
}

\begin{document}

\maketitle


\begin{abstract}

Offline preference tuning for teams of LLM agents often ranks complete team
outputs by a joint reward and applies DPO to the factorized joint likelihood.
We study how this construction matches the information available to
\emph{teammate-blind} agents, which condition on the shared prompt but not on
teammates' concurrent outputs.  Observed tuple comparisons constrain sums of
per-agent scores and, under the sparse finite designs used in practice, can
leave within-agent rankings underdetermined.  This motivates a
reference-distribution \emph{marginal advantage}: the expected team reward of
one candidate with teammates averaged out.  We treat joint, counterfactual, and
marginal pair constructions as estimators of this target.  In an estimator
analysis, teammate-averaged labels rank candidates more accurately than
joint-tuple labels ($0.920$ vs.\ $0.722$), consistent
with reduced teammate-sampling variance.  On two-agent collaborative
summarization, marginal per-agent DPO beats joint DPO on the original two
splits; a reconstructed half-size pool yields a null.  A counterfactual
anchor-swap construction sign-flips despite more accurate labels.  Cross-task results bound rather than
universalize this finding: the observed marginal gain is absent in the
compatibility-driven code cell, and it emerges at larger team size for
competent judges under an additive reward.  The evidence supports a practical
hypothesis---marginalization is most useful when teammate variation is nuisance
noise---while leaving a predictive coupling criterion to future work.
\end{abstract}

\section{Introduction}
\label{sec:intro}

Offline preference tuning for LLM teams often starts from team-level comparisons: sample several agents' outputs, score the assembled team response, and apply DPO to the factorized joint likelihood \citep{rafailov2023direct}.
This construction is not merely a thought experiment: it appears as the multi-agent DPO trainer in the open-source library accompanying recent multi-agent RL fine-tuning work \citep{liu2025llm}, and system-level DPO variants use the same factorized-likelihood idea \citep{wang2025aligning}.

\textbf{The question.} Does a team-level preference pair teach each teammate-blind agent what it should change?
We do not argue that team rewards should be decomposed by hand or replaced with per-agent reward models.
Instead, we ask a narrower offline-learning question: once a scalar team reward has been observed for sampled team outputs, which preference pairs should be given to each agent's DPO loss?
A complete team tuple is the cheapest object to score, but the teammate-blind policy later answers without seeing the teammate outputs that co-occurred in it, so tuple identity can be accidental noise.

\textbf{The challenge.} Team-level DPO is computationally natural, but its pair
design need not isolate the comparison a teammate-blind agent can use.
For agents that generate in parallel from the shared prompt, the joint likelihood factorizes and team-level DPO becomes a Bradley--Terry loss on the sum of per-agent log-ratios (Lemma~\ref{lem:factorization}).
That convenience does not by itself assign a tuple-level preference to an
individual response: component-score baselines are invariant, and a finite
comparison matrix can have a larger kernel that leaves some within-agent
contrasts unconstrained (Lemma~\ref{lem:unident}).
Moreover, a teammate-blind policy cannot condition on teammates' concurrent outputs.

\textbf{Our method.} We use the \emph{marginal advantage}---the expected team
reward for one candidate response with teammates averaged under a fixed
reference distribution---as one coordinate-wise score representable by a
teammate-blind policy's information set (Proposition~\ref{prop:marginal}).
The candidate response is still evaluated by the team reward, but its label integrates over plausible teammates instead of inheriting one arbitrary teammate draw.
Different teammate distributions can induce different representable objectives; our choice fixes the reference distribution throughout offline construction.

\begin{figure*}[t]
    \centering
    \begin{subfigure}[b]{0.44\textwidth}
        \centering
        \includegraphics[width=\textwidth]{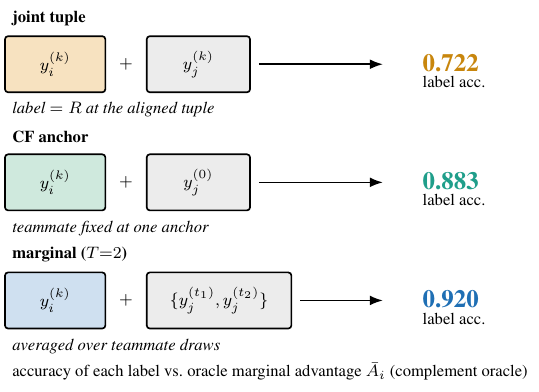}
        \caption{Pair constructions as advantage estimators.}
            \end{subfigure}\hfill
    \begin{subfigure}[b]{0.53\textwidth}
        \centering
        \includegraphics[width=\textwidth]{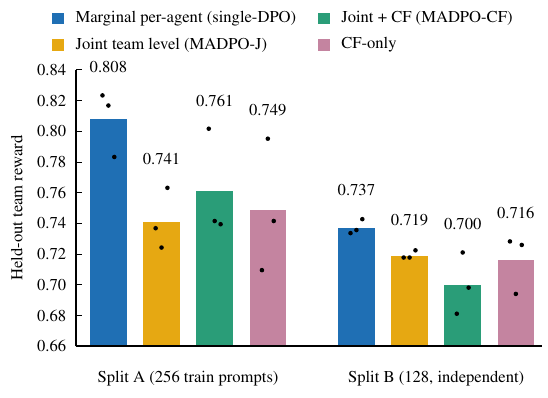}
        \caption{Held-out team reward, both splits.}
        \label{fig:hero-b}
    \end{subfigure}
    \caption{\textbf{Marginal DPO leads on the original two summarization constructions.}
    (a)~Label accuracy of each construction against a decontaminated oracle
    (Section~\ref{sec:estimators}). (b)~Final held-out team reward (bars: mean over
    3 training seeds; dots: individual seeds; $n{=}256$ eval prompts
    $\times$ 4 samples per seed). The marginal per-agent construction (blue)
    is best on every seed of both splits; better labels alone (CF anchor
    vs. joint) do not yield robust training gains---the joint$+$CF fix
    helps on split~A but reverses on split~B. A reconstructed split-B pool gives a marginal--joint null (Appendix~D).}
    \label{fig:hero}
\end{figure*}

This reframes offline pair construction as estimator design.
A joint tuple labels an agent's candidate with one aligned team reward; a counterfactual (CF) anchor labels it under one fixed teammate intervention; and a marginal construction labels it by averaging over independently drawn teammates.
These labels can be compared before training by asking how well they rank candidates according to an oracle finite-sample marginal advantage.
In an estimator analysis, marginal labels are far more accurate than joint-tuple labels ($0.920$ vs. $0.722$, decontaminated oracle), with CF anchors in between ($0.883$) (Figure~\ref{fig:hero}).
A single-draw control tests the benefit without multi-draw averaging (Section~\ref{sec:main-results}).

Training on collaborative TL;DR summarization then tests the estimator gap in the regime where it should matter most: loosely coupled rewards, where teammate samples mostly add variance to each agent's joint-tuple labels.
With two Qwen2.5-1.5B agents and matched updates, marginal beats joint on every seed of the original two splits ($+0.066$ and $+0.018$); six seeds support the larger split-A gain. A reconstructed split-B pool gives a null, showing construction sensitivity.
MADPO-CF has better diagnostic labels but sign-flips across splits, and a frozen diagnostic rejects its credit-repair claim.
Better labels are therefore evidence about the target, not a guarantee of robust optimization gains.

The broader claim is a bounded moderator hypothesis rather than a universal
ranking.
Table~\ref{tab:crosstask} summarizes the cross-task evidence.
When rewards pay for compatibility, as in CoopHumanEval helper--entry code generation, joint tuples preserve useful within-team correlation and the marginal construction no longer dominates.
Under an additive judging reward, a marginal advantage appears at $N{=}4$ after a null at $N{=}2$. Chance-level judging nevertheless favors joint, so low coupling alone does not predict success.
Competence, team size, and construction randomness remain potential moderators; they are not a calibrated selection rule.

Our contributions are:
\begin{itemize}[leftmargin=2em,itemsep=1pt,topsep=2pt]
    \item \textbf{A finite-design account of pair construction}: joint DPO factorizes, but tuple comparisons constrain only sums of component scores; we formalize the reference-marginal score and its exact additive-reward boundary.
    \item \textbf{Estimator diagnostics}: candidate rankings are evaluated before selection, with common-draw, query-budget, and loss controls.
    \item \textbf{Bounded training evidence}: a six-seed split-A gain, construction-sensitive split-B results, human content evaluation, and cross-task positive, null, and adverse cases.
\end{itemize}


\section{Related Work}
\label{sec:related}

\paragraph{Training collaborating LLMs.}
Recent work fine-tunes teams of LLM agents with on-policy multi-agent RL, including multi-agent GRPO over joint rollouts \citep{liu2025llm}, centralized- and decentralized-critic actor--critic variants \citep{liu2026learning}, verifier-shaped multi-agent post-co-training \citep{park2025maporl}, general multi-agent reinforcement fine-tuning frameworks \citep{liao2025marft}, and sequential cooperative self-play \citep{ma2024coevolving}.
These methods can use fresh reward feedback during training; the offline preference setting studied here is cheaper but must decide how a team-level reward becomes per-agent training pairs.

\paragraph{Preference data for compound systems.}
SysDPO observes that system-level preferences cannot simply be treated as component-level preferences and optimizes a system-level DAG likelihood \citep{wang2025aligning}.
We focus on teammate-blind parallel agents: we formalize the null space left by team-level comparisons and evaluate concrete pair constructions as marginal-advantage estimators.
The library of \citet{liu2025llm} ships a joint-tuple multi-agent DPO trainer whose construction---joint scalar-reward labels with a joint-factorized loss, verified in source\footnote{ \url{https://github.com/OpenMLRL/CoMLRL}.}---is exactly our joint baseline.
Other preference-generation or online DPO schemes \citep{chen2024optima,lou2024marspo,deng2024flow} optimize adjacent objectives without asking which per-agent signal is identifiable.

\paragraph{Credit assignment.}
Difference rewards and counterfactual baselines are classical tools for cooperative MARL \citep{wolpert2001optimal,foerster2018counterfactual}, and recent LLM work adapts counterfactual credit to online policy optimization \citep{ccpo2026counterfactual}.
The closest non-LLM relatives are O-MAPL, which learns from cooperative multi-agent preferences with value decomposition \citep{bui2025omaple}, and AMADPO, which formulates global--local preference inconsistency and trains agent-aware DPO \citep{kou2025offline}.
Both learn preference or value models from team comparisons. Our construction instead uses an offline team-reward oracle to rescore candidate combinations; learned-model baselines remain relevant alternatives not evaluated here.
COMA uses a centralized critic and difference rewards use counterfactual team rewards; neither requires observed per-agent rewards. Our CF controls test a simpler offline intervention construction rather than a full actor--critic method.
Fine-grained single-agent DPO methods \citep{shi2024direct,kong2025sdpo} address temporal or segment credit; our axis is inter-agent credit.
\section{What Team-Level Pairs Identify in Finite Designs}
\label{sec:theory}

\paragraph{Setting.}
Let $N$ agents with separate parameters $\pol{1},\dots,\pol{N}$ collaborate on prompt $x$.
Agent $i$ is \emph{teammate-blind}: it samples $y_i \sim \pol{i}(\cdot \mid x)$ conditioned on the shared prompt (and, in multi-turn protocols, on shared visible history), but not on teammates' concurrent outputs.
A team reward $\rew(x,y_1,\ldots,y_N)$ scores the assembled output; the reward oracle is available only during offline data construction.
Reference policies $\polref{i}$ are the pre-fine-tuning agents, and $\logratio{i}(y_i)=\log\pol{i}(y_i\mid x)-\log\polref{i}(y_i\mid x)$ denotes the DPO log-ratio.
Expectations over $y_{-i}$ are taken under the reference teammates.

\paragraph{Team-level pairs factorize.}
Given two team outputs $\tau^w \succ \tau^\ell$ for the same prompt, ranked by $\rew$, joint DPO uses
\[
\mathcal{L}_{\mathrm{J}}=-\log\bt\!\left(\beta\sum_{i=1}^N[\logratio{i}(y_i^w)-\logratio{i}(y_i^\ell)]\right).
\]
\begin{lemma}[Factorization]
\label{lem:factorization}
For teammate-blind agents, $\log\pi_{\mathrm{joint}}(y_1,\dots,y_N\mid x)=\sum_i\log\pol{i}(y_i\mid x)$, so team-level DPO is exactly a Bradley--Terry loss on the sum of per-agent log-ratios. In multi-turn protocols, the same statement holds per turn conditional on shared history.
\end{lemma}
\begin{proof}[Proof sketch]
Conditional independence gives
$\pi_{\mathrm{joint}}(y_{1:N}\mid x)=\prod_i\pol{i}(y_i\mid x)$
and the analogous reference factorization.  Hence, for a preferred--rejected
pair $(\tau^w,\tau^\ell)$,
\[
\log\frac{\pi_{\mathrm{joint}}(\tau^w)/\pi_{\mathrm{ref,joint}}(\tau^w)}
              {\pi_{\mathrm{joint}}(\tau^\ell)/\pi_{\mathrm{ref,joint}}(\tau^\ell)}
=\sum_i[\logratio{i}(y_i^w)-\logratio{i}(y_i^\ell)].
\]
Substitution into $-\log\bt(\beta\,\cdot)$ proves the claim.  For multiple
turns, the chain rule writes each trajectory likelihood as
$\prod_t\prod_i\pi_i(y_{i,t}\mid x,h_t)$; the same argument then sums over
agents and turns.  Appendix~A gives the complete derivation.
\end{proof}
The factorization makes joint-tuple DPO easy to implement, which helps explain its use as a practical multi-agent DPO trainer \citep{liu2025llm}, but it is an optimization fact, not a credit-assignment fact: the loss is mechanically feasible for decentralized agents, yet the scalar preference between two complete tuples need not contain a unique within-agent ranking.
When one tuple wins, an agent's response may have helped, hurt, or merely been paired with a strong teammate draw, and the loss cannot distinguish these cases unless the comparison design supplies additional variation.

\begin{lemma}[Invariances and finite-design null space]
\label{lem:unident}
Let $r_i(y_i\mid x)$ be per-agent implicit rewards inducing team preferences through $\Prob(\tau\succ\tau')=\bt(\alpha\sum_i[r_i(y_i)-r_i(y_i')])$.
\emph{(i)} Adding any prompt-dependent constant $c_i(x)$ to a component score
leaves every pairwise probability unchanged.  \emph{(ii)} A finite design
identifies only observed summed score differences: any $\delta$ with
$\sum_i[\delta_i(y_i^w)-\delta_i(y_i^\ell)]=0$ on every pair has identical
likelihood.  On a connected full-factorial finite design restricted to
additive scores, this kernel contains only per-component constants.
\end{lemma}
\begin{proof}[Proof sketch]
	Fix $x$ and write $S(\tau)=\sum_i r_i(y_i\mid x)$. Replacing
	$r_i$ by $r_i+c_i(x)$ shifts every team score by
	$C(x)=\sum_i c_i(x)$, which cancels from $S(\tau)-S(\tau')$;
	thus all Bradley--Terry probabilities are unchanged, proving (i).
	For (ii), a perturbation $\delta$ changes the logit of an observed pair
	$(\tau^w,\tau^\ell)$ by
	$\alpha\sum_i[\delta_i(y_i^w)-\delta_i(y_i^\ell)]$.
	If this quantity is zero on every observed pair, the likelihood is identical.
	Conversely, on a connected full-factorial design, strict monotonicity of
	$\sigma$ implies that identical probabilities give identical score
	differences on every edge, hence $\sum_i\delta_i(y_i)=C$ for every tuple.
	Varying one coordinate while fixing all others shows that each
	$\delta_i(y_i)$ is constant in $y_i$. Therefore, only per-component
	constants remain in the kernel, whose sum is an unidentifiable global shift.
	The full proof is in Appendix~A.
\end{proof}
Baseline invariance does not change rankings; the practical issue is the larger
kernel of sparse designs, which can leave contrasts unconstrained.
If candidate $y_i^{(a)}$ is only observed with a weak teammate and $y_i^{(b)}$ only with a strong teammate, the team labels can prefer the second tuple even when $y_i^{(a)}$ would be better after averaging over teammates.
Marginal pair construction attacks exactly this variance by re-pairing each candidate with multiple teammate draws during data construction.

\paragraph{The teammate-blind target.}
One fixed-reference coordinate objective representable by a teammate-blind policy is the marginal block advantage
\begin{equation}
    \marg{i}(y_i\mid x)=\E_{y_{-i}\sim\polref{-i}}[\rew(x,y_i,y_{-i})]-b_i(x),
    \label{eq:marginal}
\end{equation}
where the prompt-level baseline $b_i(x)=\E_{y_i'\sim\polref{i},\,y_{-i}\sim\polref{-i}}[\rew(x,y_i',y_{-i})]$ makes $\marg{i}$ the expected gain of $y_i$ over a reference draw.
Since $b_i(x)$ is constant across candidates at fixed $x$, it cancels in every pairwise comparison and hence in the DPO loss; labels may therefore omit it (Proposition~\ref{prop:marginal}).
\begin{proposition}[Reference-marginal score and DPO target]
\label{prop:marginal}
Fix $\polref{-i}$.  On a connected comparison graph, Bradley--Terry labels with
score $\marg{i}$ identify it up to a per-prompt constant, where identification is a population statement about edge probabilities: a single binary label per edge does not pin down score differences in finite samples.  When representable,
the population DPO solution is the regularized tilt
$\pol{i}^{*}\propto\polref{i}\exp(\marg{i}/\lambda)$.  Before pair selection, a
$T$-draw score using independent reference blocks is unbiased for $\marg{i}+b_i$ with variance
$O(1/T)$.  These claims assume the stated score model and fixed reference
teammates; they imply neither unbiased selected pairs nor team optimality under
interacting rewards.
\end{proposition}
\begin{proof}[Proof sketch]
With fixed Bradley--Terry scale $\alpha$, invertibility of $\bt$ recovers
$\marg{i}(y)-\marg{i}(y')$ on every observed edge.  Connectivity makes path
sums well defined and identifies all scores up to one additive constant.
Let $\rho(y)=\log[\pol{i}(y\mid x)/\polref{i}(y\mid x)]$.  The Bayes population
DPO logits match the label logits when
\[
\beta[\rho(y)-\rho(y')]
=\alpha[\marg{i}(y)-\marg{i}(y')],
\]
so $\rho=\marg{i}/\lambda+c(x)$ with $\lambda=\beta/\alpha$; normalization
gives the stated tilt, equivalently the maximizer of
$\E_{\pol{i}}[\marg{i}]-\lambda\mathrm{KL}(\pol{i}\Vert\polref{i})$.
Finally, the pre-selection score
$T^{-1}\sum_t\rew(x,y_i,y_{-i}^{(t)})$ is a sample mean: its expectation is
$\marg{i}+b_i$ and its variance is
$\operatorname{Var}_{\polref{-i}}[\rew(x,y_i,y_{-i})]/T$.
Nonlinear winner--loser selection need not preserve unbiasedness.  Full proof
is in Appendix~A.
\end{proof}

The additive-reward case gives an exact boundary. If
$R(x,y_{1:N})=\sum_j f_j(x,y_j)$, then each marginal score equals
$f_i(x,y_i)$ up to a prompt-dependent constant, so any profile of
unregularized coordinate-wise maximizers also maximizes the team reward.
With interaction rewards, however, marginalization averages compatibility
under $\pi_{-i}^{\mathrm{ref}}$, and coordinate-wise optima need not be jointly
optimal (Corollary~A.4 and Remark~A.5 in Appendix~A).

\paragraph{Estimator view.}
Thus pair construction is statistical design: averaging can reduce teammate
noise in estimates of $\marg{i}$, whereas aligned tuples may retain useful
compatibility information under interacting rewards.
Table~\ref{tab:constructions} summarizes the three constructions evaluated below.

\begin{table*}[t]
\centering
\caption{Candidate-score estimators in the label diagnostic. Each raw score estimates $\marg{i}+b_i$. Here the CF anchor is an unselected reference draw; the training stream instead selects anchors by reward rank. Joint and one-anchor scores have the same single-score marginal variance under reference sampling; common teammates change the variance of candidate differences. Appendix~D maps the training arms to calls, pairs, and losses.}
\label{tab:constructions}
\begin{tabular}{llll}
\toprule
Construction & Score for candidate $y_i^{(k)}$ & Teammate contexts & Ranking noise \\
\midrule
Joint tuple ($\dsetJ$) & $\rew(y_i^{(k)}, y_{-i}^{(k)})$ & one per candidate & different contexts \\
CF diagnostic & $\rew(y_i^{(k)}, y_{-i}^{(0)})$ & one shared anchor & anchor-dependent \\
Marginal ($\dsetM$) & $\tfrac{1}{T}\sum_t\rew(y_i^{(k)}, y_{-i}^{(t)})$ & $T$ shared draws & difference variance $\propto1/T$ \\
\bottomrule
\end{tabular}
\end{table*}
\section{Pair Constructions as Advantage Estimators}
\label{sec:estimators}

\paragraph{Constructions.}
For each prompt, we sample $M$ reference-policy candidates per agent.
\textbf{Joint tuples} ($\dsetJ$) align candidates by sample index, score complete teams, and use the best-vs-worst team pair to train all agents through Lemma~\ref{lem:factorization}.
\textbf{CF training} ($\dsetCF$) chooses four anchor tuples by reward rank, swaps two candidates per agent at each anchor, and keeps changes exceeding $0.5\hat\sigma$ (Appendix~C). Its reward-selected anchors differ from the unselected anchor in the label diagnostic.
\textbf{Marginal} ($\dsetM$) scores each candidate by averaging its team reward over $T$ independently drawn teammate blocks, then selects the best-vs-worst candidates for that agent.
We use common random teammates: all candidates for one agent and prompt are compared against the same teammate draws.
The original diagnostic and primary training comparisons share candidate pools and a reward oracle; the arms also differ in pair selection and loss. Additional budget-control pools are identified separately.
Joint tuples spend one reward call per aligned team and preserve any correlation among teammates that was present in the sampled tuple.
CF anchors spend reward calls on single-agent interventions around a fixed teammate context, which can isolate whether a candidate changes the team score at that anchor but can still rank candidates differently from their average performance.
Marginal labels spend extra reward calls to average away teammate draws.
Their cost is explicit: per prompt with $M$ candidates and $N{=}2$ agents, joint tuples need $M$ team evaluations, whereas a $T$-draw marginal construction needs $NMT$ ($2M$ at $T{=}1$, $4M$ at $T{=}2$).
For the length reward, construction took 0.37 GPU-h shared across arms on split B. Section~\ref{sec:main-results} also reports an equal-total-query control.

\paragraph{Label test.}
Before running the estimator analysis, we froze hypotheses and decision rules: H1, marginal $T{=}2$ labels beat CF-anchor labels; H2, CF-anchor labels beat joint tuples; H3, a single-draw marginal label need not beat the anchor at matched reward-call budget.
The analysis uses 64 fresh prompts, 16 candidates per agent, and the full $16\times16$ reward cross, which yields every construction's labels and a finite-sample oracle marginal advantage for each candidate.
The primary analysis uses prompt-level bootstrap units and a decontaminated oracle that excludes each label source's own teammate draws; the appendix reports the correction log and confirms that verdicts are unchanged under both oracle definitions.
We test labels before training: a construction that cannot rank candidates by its own target makes any downstream win hard to interpret.
Conversely, label accuracy is not sufficient for a training win: DPO also depends on pair counts, margins, KL strength, and which candidates survive selection.

\paragraph{Results and prediction.}
Marginal $T{=}2$ labels reach ranking accuracy $0.920$, CF-anchor $0.883$, single-draw marginal $0.850$, and joint tuples $0.722$.
Both positives pass: H1 is $+0.037$ with CI$_{95}$ $[+0.003,+0.071]$, and H2 is $+0.161$ with CI$_{95}$ $[+0.132,+0.189]$.
H3 is inconclusive ($-0.032$, CI$_{95}$ $[-0.073,+0.009]$): we detect no one-draw advantage over the anchor.
Because label quality need not map monotonically to optimization, we make only the extremes prediction: the largest estimator gap, marginal versus joint, should appear in training.
The CF-anchor middle case tests whether intermediate label gains survive DPO optimization.
An independent-oracle diagnostic gives accuracy $0.868/0.895/0.923/0.936$ at $T{=}1/2/4/8$, versus $0.754$--$0.867$ with independent draws per candidate. Common draws reduce candidate-\emph{difference} variance (Appendix~D). The reported SE uses estimated $\sigma/\sqrt T$; $T{=}2$ is a low-cost choice, without evidence of downstream saturation. Near-tie pairs excluded by the $0.02$ oracle-gap rule remain outside this diagnostic.
\section{Experiments}
\label{sec:experiments}

\subsection{Protocol}
\label{sec:protocol}
\textbf{Task and reward.}
We use collaborative TL;DR summarization adapted from \citet{liu2025llm}: agent~1 writes a concise summary ($\sim$220 characters), agent~2 writes a detailed one ($2$--$3\times$ longer), and a verifiable reward scores the joint length-profile match in $[0,1]$.
Prompts come from the TL;DR corpus \citep{stiennon2020learning}.
The reward is team-level but only loosely coupled: a teammate's sampled length mostly changes the scalar score seen by the other agent rather than changing what that agent should write, which creates the label noise the theory predicts while avoiding subjective judging.

\textbf{Models and training.}
Two Qwen2.5-1.5B-Instruct agents \citep{qwen2025qwen25} use separate LoRA adapters \citep{hu2022lora}; the DPO reference is the same model with adapters disabled.
All offline arms train from frozen reference-policy rollouts (16 candidates per agent per prompt), for three passes capped at 600 optimizer updates; no arm queries the reward during training.
Marginal and joint arms are update-matched at 384 updates on split A and 192 on split B; larger CF-stream arms hit the 600 cap, which favors the arms our conclusions count against.

\textbf{Arms and controls.}
We compare marginal per-agent DPO ($\dsetM$, $T{=}2$), joint team-level DPO ($\dsetJ$), MADPO-CF ($\dsetJ+\dsetCF$), CF-only ($\dsetCF$), and a label/loss control that keeps the joint pairs but trains them with $N$ independent per-agent losses (``joint labels + per-agent loss'', Section~\ref{sec:main-results}).
Joint DPO is the relevant baseline (same candidates, reward oracle, model class, and optimizer); online MAGRPO is context only.
A single-agent reward baseline is not the target comparison, since the supervision is the same team reward.

\textbf{Evaluation.}
We evaluate 256 held-out prompts with 4 samples per prompt and 3 training seeds. Revised training CIs use 10k prompt-cluster resamples after averaging paired seed differences within prompt; they condition on the trained checkpoints. We also report seed wins and a six-seed split-A check (Appendix~D).
All arms run on an original 256-prompt split and an independent non-overlapping 128-prompt split.
These are distinct original constructions; a later reconstruction of split B tests sensitivity to the candidate pool.

\subsection{Main result: marginal beats joint on loose-coupled summarization}
\label{sec:main-results}
Table~\ref{tab:main} and Figure~\ref{fig:hero-b} give the main comparison.
Marginal per-agent DPO beats joint DPO on every seed of both splits: $+0.066$ on split A (CI$_{95}$ $[+0.058,+0.075]$) and $+0.018$ on split B (CI$_{95}$ $[+0.009,+0.027]$).
The reference team averages $0.665$ (A) and $0.719$ (B); its split-A seed range is $0.630$--$0.714$. Marginal is above these means on both original splits, while joint improves on A and matches the rounded reference mean on B.
Three additional split-A seeds give $+0.061$ $[+0.027,+0.095]$ under a crossed seed/prompt bootstrap, 6/6 positive (one-sided sign test $p{=}0.016$), conditional on one construction.

Two controls refine the interpretation. On a newly constructed pool, $T{=}1$ marginal beats joint ($0.781$ vs.\ $0.662$, $+0.119$ $[+0.109,+0.129]$, 3/3; 384 updates each). This removes multi-draw averaging, but still uses twice the total reward calls. Equalizing total calls at 32 per prompt---joint $M{=}32$ versus marginal $M{=}16,T{=}1$---gives $+0.087$ $[+0.079,+0.096]$ (3/3). These pool-specific controls do not isolate the downstream effect of increasing $T$ (Appendix~D).

On the original split-A pool, joint labels with per-agent losses reach $0.744$: $+0.002$ $[-0.005,+0.009]$ versus joint, but $0.064$ below marginal. This supports a label-construction benefit beyond the loss-only change on A.
On a reconstructed split-B pool, joint/control/marginal reach $0.753/0.754/0.755$; marginal minus joint is $+0.002$ $[-0.007,+0.011]$, 2/3 seeds. Thus the original B gain is construction-sensitive; the fresh-pool loss control does not establish a marginal-label benefit there.

\begin{table*}[t]
	\centering
	\caption{Original TL;DR constructions (2$\times$Qwen2.5-1.5B, LoRA). Mean $\pm$ population std across 3 seeds; 256 eval prompts $\times$ 4 samples per seed. Marginal/joint use 384/192 updates on A/B; CF-stream arms reach the 600 cap. $\Delta$ uses the displayed split's joint baseline and revised 10k prompt-cluster bootstrap CIs, conditional on checkpoints; intervals are pointwise and bold excludes zero. A: 256 training prompts, 256/2276/512 joint/CF/marginal pairs; B: 128 prompts, 128/1163/256 pairs. The A loss control shares its original pool; the reconstructed B three-arm comparison is reported separately in Appendix~D. Online MAGRPO uses 0.5B full fine-tuning and is context only.}
	\label{tab:main}
	\footnotesize
	\resizebox{\textwidth}{!}{%
		\begin{tabular}{lcccc}
			\toprule
			& \multicolumn{2}{c}{Split A} & \multicolumn{2}{c}{Split B (independent)} \\
			\cmidrule(lr){2-3}\cmidrule(lr){4-5}
			Pair construction & Reward & $\Delta$ vs.\ joint & Reward & $\Delta$ vs.\ joint \\
			\midrule
Reference team (untrained) & 0.665 & --- & 0.719 & --- \\
Marginal per-agent DPO & 0.808 $\pm$ 0.018 & \textbf{+0.066 [+0.058, +0.075]} & 0.737 $\pm$ 0.004 & \textbf{+0.018 [+0.009, +0.027]} \\
Joint + CF (MADPO-CF) & 0.761 $\pm$ 0.029 & \textbf{+0.019 [+0.011, +0.027]} & 0.700 $\pm$ 0.016 & \textbf{-0.019 [-0.029, -0.010]} \\
CF-only & 0.749 $\pm$ 0.035 & +0.007 [-0.001, +0.016] & 0.716 $\pm$ 0.016 & -0.003 [-0.012, +0.006] \\
Joint team-level (MADPO-J) & 0.741 $\pm$ 0.016 & --- & 0.719 $\pm$ 0.002 & --- \\
Joint labels $+$ per-agent loss & 0.744 $\pm$ 0.007 & +0.002 [-0.005, +0.009] & --- & --- \\
\midrule
\emph{Online MAGRPO (context)} & --- & --- & 0.734 $\pm$ 0.013 & --- \\
\bottomrule
	\end{tabular}}
\end{table*}

\subsection{The counterfactual fix does not replicate}
\label{sec:cf-fails}
MADPO-CF, our anchor-swap fix, beats joint DPO on split A ($+0.019$, CI$_{95}$ $[+0.011,+0.027]$) but reverses on split B ($-0.019$, CI$_{95}$ $[-0.029,-0.010]$).
For CF-only we detect no difference from joint on either split.
A frozen credit diagnostic rejects MADPO-CF's credit-repair claim at both 0.5B and 1.5B scales (Appendix~C).
The unselected-anchor diagnostic improves on joint labels, but the training stream also changes anchor selection, thresholds, and loss mixtures. Its failure therefore shows that diagnostic label accuracy alone does not guarantee robust optimization gains.

\subsection{Cross-task evidence: coupling as a candidate moderator}
\label{sec:crosstask}
Table~\ref{tab:crosstask} uses one contrast, marginal minus joint, across all cross-task cells.
All rows use frozen training artifacts and matched updates. Of two prospective interaction-share predictions, keyword-split succeeds and GSM8K fails (1/2); GSM8K is retained as exploratory because its roles are redundant. A separate team-size prediction succeeds (1/1; Appendix~E). The threshold remains a descriptive hypothesis, not a validated selector.

\textbf{Measuring coupling.}
By \emph{coupling} we mean the interaction term in $R(y_1, y_2) = f_1(y_1) + f_2(y_2) + g(y_1, y_2)$.
Interaction share is the residual variance after an additive fit over full
$8\times8$ reward grids (defined after the initial campaigns).  It is $0.000$
for judging (CI$_{95}$ $[0.000,0.000]$), $0.132$ for summarization
($[0.116,0.149]$), and $0.188$ for code ($[0.102,0.282]$; 12 non-flat grids).
These values are compatible with the account below, but their post-hoc
definition, overlapping intervals, and competence dependence preclude a
calibrated cutoff.

\begin{table*}[t]
	\centering
			\caption{\textbf{Cross-task outcomes.} Marginal minus joint, 3 seeds, revised 10k prompt-cluster CI$_{95}$ conditional on checkpoints; bold excludes zero (pointwise). Training updates are matched; parity-corrected runs are used (Appendix~E). \emph{Base} is the untrained reference mean. Code uses Qwen2.5-Coder-3B \citep{hui2024qwen25coder}. The adverse 1.5B judging result occurs near chance; low competence limits its interpretation but does not erase the negative contrast. GSM8K is the failed registered prediction, retained as exploratory.}
	\label{tab:crosstask}
	\small
	\resizebox{\textwidth}{!}{%
		\begin{tabular}{llcccccc}
			\toprule
			Task & Coupling & Agents & Base & Joint & Marginal & $\Delta$ (M$-$J) [CI$_{95}$] & seeds \\
			\midrule
Summarization (split A) & loose & 1.5B$\times$2 & 0.665 & 0.741 & 0.808 & \textbf{+0.066 [+0.058, +0.075]} & 3/3 \\
Summarization (split B) & loose & 1.5B$\times$2 & 0.719 & 0.719 & 0.737 & \textbf{+0.018 [+0.009, +0.027]} & 3/3 \\
CoopHumanEval (code) & strong & Coder-3B$\times$2 & 0.545 & 0.622 & 0.626 & +0.004 [-0.023, +0.030] & 2/3 \\
Role-based code (HumanEval) & loose & Coder-3B$\times$2 & 0.017 & 0.046 & 0.152 & \textbf{+0.106 [+0.069, +0.147]} & 3/3 \\
UltraFeedback (judging) & none & 1.5B$\times$4 & 0.500 & 0.532 & 0.506 & \textbf{-0.026 [-0.049, -0.005]} & 1/3 \\
UltraFeedback (judging) & none & 7B$\times$2 (4-bit) & 0.750 & 0.726 & 0.740 & +0.014 [-0.018, +0.044] & 3/3 \\
Keyword-split summ.\ (prosp.) & loose & 1.5B$\times$2 & 0.175 & 0.258 & 0.290 & \textbf{+0.032 [+0.015, +0.049]} & 3/3 \\
UltraFeedback (prosp.) & none & 7B$\times$4 (4-bit) & 0.771 & 0.740 & 0.775 & \textbf{+0.035 [+0.010, +0.061]} & 3/3 \\
GSM8K dual-solver (prosp., expl.) & loose & 1.5B$\times$2 & 0.573 & 0.650 & 0.660 & +0.010 [-0.017, +0.037] & 2/3 \\
\bottomrule
	\end{tabular}}
\end{table*}

\textbf{Loose coupling.}
The two TL;DR splits are the primary loose-coupled case: teammate averaging improves labels and translates into training gains.
For split-A seed 42, procedural metrics show more new vocabulary in the long summary ($+0.031$, $[+0.016,+0.047]$), with no detected style or normalized-transition difference. A blind 7B judge favors marginal on coverage, faithfulness, and complementarity ($+0.18/+0.06/+0.26$). One human annotator prefers marginal overall on 69/100 prompts; a second independently checks 20. Complementarity has 53 wins, 33 ties, and 14 losses; faithfulness is inconclusive. These checks concern those checkpoints, not all seeds.
Keyword-split summarization matches its prospective prediction ($+0.032$, CI$_{95}$ $[+0.015,+0.049]$, 3/3 seeds).
The interaction-share threshold is descriptive, not predictive (Appendix~E).
A role-based code cell (Appendix~E) is also loose and shows the largest observed marginal advantage, but its seven training pairs and near-floor base make it an under-powered semantic check.

\textbf{Strong coupling.}
In CoopHumanEval \citep{liu2025llm}, the entry-point function must call the helper written by its teammate, so aligned tuple correlation is useful signal.
Under exact update parity, no shaped-reward difference is detected ($+0.004$, CI$_{95}$ $[-0.023,+0.030]$, 2/3 seeds); both exceed the untrained mean ($0.545$).
Strict Pass@1 points the other way: $0.438$ for the untrained team, $0.490$ for joint, $0.391$ for marginal.
With 16 problems the gap ($+0.099$, $[+0.010,+0.203]$) coexists with a 7/11 sign test, so we read it as directional.
A separate LLM-judged non-additive reward (probe interaction share $0.247$) gives $+0.0114$ under the original rubric across three seeds. A seed-42 check on newly generated outputs gives $+0.0086/+0.0021/-0.0010$ under the original/order-permuted/reworded rubrics. This advantage is rubric-sensitive; these results do not establish a null, and the original-rubric contrast is a counterexample to the rule's high-share prediction (Appendix~D).

\textbf{Decoupling.}
UltraFeedback judging \citep{cui2024ultrafeedback} has an additive team reward.
At 1.5B the judges are near chance and below the competence floor.
At 7B, $N{=}2$ is inconclusive despite marginal leading all seeds, and neither arm exceeds the untrained mean ($0.750$ vs.\ $0.726$ joint, $0.740$ marginal). At $N{=}4$, the prospective contrast is positive ($+0.035$, CI$_{95}$ $[+0.010,+0.061]$, 3/3 seeds).
Read against base, the $N{=}4$ contrast separates because joint falls below the untrained panel ($0.740$ vs.\ $0.771$) while marginal matches it ($0.775$): here the choice decides whether training preserves the panel, not how far it improves it.
When the base judges are too weak, averaging more samples only averages weak signal.

\subsection{Context and scope}
\label{sec:context}
Our reproduction of on-policy multi-agent GRPO \citep{liu2025llm} reaches $0.734\pm0.013$ with 0.5B full fine-tuning on split B, next to offline marginal DPO's $0.737\pm0.004$; because scale and paradigm differ, this is context only.
The primary campaign uses verifiable rewards; the later judge-reward extension broadens reward type but shares its evaluator with construction.
\section{Discussion and Limitations}
\label{sec:discussion}

\paragraph{Estimator quality is not optimization theory.}
The estimator ordering explains the largest gap, but CF-anchor labels improve
while MADPO-CF sign-flips.  Pair counts, margins, loss mixtures, and
anchor selection also matter; label accuracy is therefore a diagnostic,
not a guarantee of training gains.

\paragraph{How to read the moderator.}
The cross-task results support a qualitative hypothesis, not a scalar law:
averaging helps when teammate variation is nuisance, aligned tuples when
compatibility is rewarded.

\paragraph{What marginalization does---and does not do.}
Marginalization projects team reward onto a teammate-blind policy's information
set: it ranks a candidate against reference teammates rather than its accidental
tuple.  It neither decomposes reward nor recovers causal, Shapley-style, or
unique individual credit, and averaging removes tuple-specific variation the
policy cannot observe while possibly discarding useful alignment.

\paragraph{Scope and transparency.}
Evidence covers Qwen2.5 at 1.5B/3B/7B, $N\in\{2,4\}$, three primary seeds and six on split A. Content judgments cover one original seed; the non-additive extension uses an LLM judge. Split-B construction sensitivity and limited semantic-task sizes restrict generalization.
After one offline fine-tuning round, re-labelling 32 prompts gives $\rho{=}0.97$ (ceiling $0.97$) for the short-role ranking but $\rho{\approx}0.01$ (ceiling $0.77$) for the long role as its partner lengthens by $65\%$. Fixed labels can become substantially stale; the same frozen data do not make drift affect both objectives equally. The selection bound does not guarantee DPO behavior near ties or joint adaptation (Appendix~A).

\paragraph{What the controls establish.}
The loss control changes the loss while keeping joint-tuple preferences fixed;
the single-draw control changes pair construction without averaging multiple
teammate draws. These controls test whether independent losses suffice and
whether a benefit requires multi-draw averaging. On split A, the loss change
alone is insufficient, whereas single-draw construction retains a gain on its
own pool. The equal-query experiment tests a fixed reward-call allocation.
Together, these comparisons support the construction as a package, without
isolating a unique averaging effect or establishing optimal compute allocation.

\paragraph{Selection margins in the training data.}
In frozen split A, no joint pair and only 6 of 512 marginal pairs have a saved
winner--loser gap below $0.10$; none fall below $0.05$ (medians $0.67$ and
$0.40$; Appendix~A). Filtering at $0.10$ would affect few observed pairs.
Marginal gaps are finite-$T$ estimates rather than independent-oracle margins:
these counts do not bound true near-tie mislabelling or downstream policy
sensitivity. Thresholded or soft-label retraining remains untested.

\paragraph{Practical evaluation.}
For a new task, resample reference teammates to inspect changes in candidate
rankings, then compare constructions under an explicit total reward-query
budget. Report candidate-generation cost separately. Final evaluation should
score the assembled team on prompts held out from data construction, including
content or functional quality beyond the construction reward where available.
Repeated training seeds assess optimization
variability conditional on a pool; repeated candidate collection probes
construction variability. These checks support empirical comparison, without
turning interaction share into a validated method-selection rule.
\section{Conclusion}
\label{sec:conclusion}

Team-level DPO is easy to implement for teammate-blind teams because the joint
likelihood factorizes, yet a sparse tuple design can leave the within-agent
comparisons those policies need weakly constrained.  We therefore treat pair
construction as estimator design for a reference-marginal score.  Marginal
pairs improve the original two summarization constructions, with six-seed
support on A but a reconstructed-pool null on B. Human judgments support
content benefits for one tested checkpoint. CF diagnostics, cross-task
failures, and label drift bound the conclusion: construction matters, while
predictive method selection and joint-adaptation guarantees remain open.
\clearpage
\bibliography{references}

\input{appendix}

\end{document}

%% file: appendix.tex
\appendix

\section{Proofs and Formal Statements}
\label{app:proofs}

\textbf{What the theory claims, and what it does not.}
At a fixed reference teammate distribution the paper claims: (i) the marginal
block advantage of Equation~(1) is a coordinate objective that a teammate-blind
policy can represent, and Bradley--Terry labels with that score identify it up to
a per-prompt constant (Proposition~3.3); (ii) under additive
rewards it coincides with the per-agent component
(Corollary~A.4); (iii) a pair construction fixes which score
contrasts are identifiable and how noisy they are
(Lemmas~3.1--3.2, Remark~A.7).
It does not claim that the selected finite-$T$ label is unbiased (selection is
nonlinear), that coordinate-wise maximizers form a team optimum when the reward
is non-additive (Remark~A.5), or that the target is invariant
to the teammates changing during training (Remark~A.6).
Two other representable targets are out of scope: the advantage under the
\emph{learned} teammate distribution, and an interaction-aware objective over the
joint tuple; both would change the construction and the reward-query budget, so
Equation~(1) is one fixed-reference coordinate objective, not the unique natural
target.

\subsection{Assumptions}
\label{app:assumptions}
\begin{assumption}[Candidate support]
		\label{ass:coverage}
		For each agent $i$ and prompt $x$, candidate responses are drawn from
		$\polref{i}$.  All finite-data statements concern only the sampled
		candidates; population statements concern
		$\operatorname{supp}\,\polref{i}(\cdot\mid x)$.
\end{assumption}
\begin{assumption}[Fixed construction distribution]
		\label{ass:fixed}
		Within a per-agent comparison, the prompt $x$ and any shared 
		history are fixed.  Marginal scores average teammate blocks drawn from
		the fixed reference distribution $\polref{-i}$; anchor scores instead
		condition on one fixed teammate block.
\end{assumption}
\begin{assumption}[Comparison model and connectivity]
		\label{ass:noise}
		For the population identification statement, pair labels follow
		$\Prob(y_i\succ y_i')=\bt(\alpha[s_i(y_i)-s_i(y_i')])$ for fixed
		$\alpha>0$, and the
		comparison graph on the relevant candidate support is connected.
		Thresholded deterministic labels used in the experiments are treated as
		a construction heuristic and are not claimed to satisfy this stochastic
		model exactly.
\end{assumption}

\subsection{Proof of Lemma~3.1}
Fix a prompt $x$.  Teammate-blind generation makes concurrent outputs
conditionally independent, hence
\[
\begin{aligned}
 \pi_{\mathrm{joint}}(y_{1:N}\mid x)
 &=\prod_{i=1}^{N}\pol{i}(y_i\mid x),\\
 \pi_{\mathrm{ref,joint}}(y_{1:N}\mid x)
 &=\prod_{i=1}^{N}\polref{i}(y_i\mid x).
\end{aligned}
\]
For a chosen tuple $\tau^w$ and rejected tuple $\tau^\ell$, the joint DPO
logit is therefore
\[
\begin{aligned}
&\beta\left[
 \log\frac{\pi_{\mathrm{joint}}(\tau^w\mid x)}
          {\pi_{\mathrm{ref,joint}}(\tau^w\mid x)}
-\log\frac{\pi_{\mathrm{joint}}(\tau^\ell\mid x)}
          {\pi_{\mathrm{ref,joint}}(\tau^\ell\mid x)}
\right] \\
&\quad =
\beta\sum_{i=1}^{N}\left[
 \log\frac{\pol{i}(y_i^w\mid x)}{\polref{i}(y_i^w\mid x)}
-\log\frac{\pol{i}(y_i^\ell\mid x)}{\polref{i}(y_i^\ell\mid x)}
\right],
\end{aligned}
\]
which is exactly the Bradley--Terry logit in Lemma~3.1.  Applying
$-\log\bt(\cdot)$ gives the stated loss.

For a multi-turn protocol, let $h_t$ be the shared history before turn
$t$.  The chain rule and per-turn teammate blindness give
$\pi_{\mathrm{joint}}(\tau\mid x)
=\prod_t\prod_i\pi_i(y_{i,t}\mid x,h_t)$, with the same factorization for the
reference.  Taking log-ratios again yields a sum over agents and turns. \qed

\subsection{Proof of Lemma~3.2}
\emph{ (i).}
Fix a prompt $x$ and team outputs $\tau=(y_1,\dots,y_N)$ and
$\tau'=(y_1',\dots,y_N')$.  For arbitrary constants $c_i(x)$, replacing
$r_i$ by $r_i+c_i(x)$ contributes
$\sum_i[c_i(x)-c_i(x)]=0$ to every Bradley--Terry score difference.  Pairwise
preferences therefore do not determine any component's prompt-level baseline.
The frequently used ``inter-agent transfer'' parameterization
$\sum_i c_i(x)=0$ also keeps the absolute summed score, but that extra
constraint is not needed for pairwise invariance.

\emph{ (ii).}
Each Bradley--Terry likelihood term for a comparison $(\tau^w, \tau^\ell) \in \mathcal{D}$ depends on the perturbed rewards $r_i + \delta_i$ only through
$\sum_i [(r_i + \delta_i)(y_i^w) - (r_i + \delta_i)(y_i^\ell)]
= \sum_i [r_i(y_i^w) - r_i(y_i^\ell)] + \sum_i [\delta_i(y_i^w) - \delta_i(y_i^\ell)]$;
the constraint zeroes the second sum on every observed comparison, so the likelihood of $\mathcal{D}$ is unchanged.
This kernel can be larger than the baseline invariance: responses absent from
$\mathcal{D}$ are unconstrained, and sparse aligned tuples can leave additional
linear dependencies even among observed candidates.  Conversely, suppose a
finite candidate design is full factorial and its team-comparison graph is
connected.  If two additive component-score families induce identical
pairwise probabilities, their summed team scores differ by one constant over
the connected design.  Varying one coordinate while holding the others fixed
then shows that each $\delta_i(y_i)$ is constant in $y_i$.  Thus the remaining
kernel consists of per-component constants; their sum is the globally
unidentifiable team-score constant. \qed

\subsection{Proof of Proposition~3.3}
Fix agent $i$, prompt $x$, and $\polref{-i}$.  Under
Assumption~\ref{ass:noise}, the logistic link is strictly monotone and its scale
$\alpha$ is fixed, so every Bradley--Terry edge probability identifies the
corresponding score difference.
Summing edge differences along paths identifies
$s_i$ up to one additive constant.  Setting $s_i=\marg{i}$ proves the first
claim on the support specified by Assumption~\ref{ass:coverage}.

For the population DPO statement, assume the policy class can represent the
resulting tilt.  Its modeled logit is
$\beta[(\log\pol{i}/\polref{i})(y_i)-
(\log\pol{i}/\polref{i})(y_i')]$.  Matching the true Bradley--Terry logit
$\alpha[\marg{i}(y_i)-\marg{i}(y_i')]$ gives
\[
\begin{aligned}
  \pol{i}^{*}(y_i\mid x)
  &=\frac{\polref{i}(y_i\mid x)}
  {Z_i(x)}
  \exp\!\left(\frac{\marg{i}(y_i\mid x)}{\lambda}\right),\\
  \lambda&=\beta/\alpha,
\end{aligned}
\]
which is equivalently the maximizer of
$\E_{\pol{i}}[\marg{i}]-\lambda
\mathrm{KL}(\pol{i}\Vert\polref{i})$.  At finite $\lambda$ this is a
regularized tilt, not an unregularized maximizer; only as
$\lambda\rightarrow0$ does it concentrate on marginal-score maximizers.

Finally, let
$\widehat m_{i,T}(y_i)=T^{-1}\sum_{t=1}^{T}
\rew(x,y_i,y_{-i}^{(t)})$ with independent
$y_{-i}^{(t)}\sim\polref{-i}$.  Before pair selection,
$\E[\widehat m_{i,T}(y_i)]=\marg{i}(y_i\mid x)+b_i(x)$ and
$\operatorname{Var}[\widehat m_{i,T}(y_i)]
=\operatorname{Var}_{\polref{-i}}[\rew(x,y_i,y_{-i})]/T$.
Common random teammate blocks correlate candidate estimates but do not change
their marginal expectations. For fixed candidates $y,y'$, let
$D(z)=\rew(x,y,z)-\rew(x,y',z)$, where $z\sim\polref{-i}$.
The estimated \emph{difference} under shared independent blocks has variance
$\operatorname{Var}[D(z)]/T$. Under independent blocks for the two candidates it is
$(\operatorname{Var}[\rew(x,y,z)]+\operatorname{Var}[\rew(x,y',z)])/T$.
Positive cross-candidate covariance therefore lowers difference variance;
the diagnostic in Appendix~D measures this effect. Single-score variance
alone does not determine ranking accuracy.
These formulas assume fresh independent reference blocks. The implementation
samples teammate indices with replacement from each frozen $M$-candidate
pool. Conditional on that pool the same formulas hold for its empirical
distribution; increasing T does not remove error between the finite-pool
marginal and the population target.
Winner--loser selection is nonlinear, so we do not claim that the selected
finite-$T$ pair label is itself unbiased.
For a construction-level bound, let $\tilde R_k=R_k+\varepsilon_k$ for $M$
fixed candidate scores, with centered sub-Gaussian errors satisfying
$\E e^{t\varepsilon_k}\le e^{t^2\sigma^2/2}$ for every $k,t$.
Set $\hat k=\arg\max_k\tilde R_k$ and $k^\ast=\arg\max_k R_k$.
A union bound gives $\max_k|\varepsilon_k|\le\delta/2$ with probability
at least $1-2M e^{-\delta^2/(8\sigma^2)}$. On this event,
$R_{\hat k}\ge\tilde R_{\hat k}-\delta/2
\ge\tilde R_{k^\ast}-\delta/2\ge R_{k^\ast}-\delta$.
At confidence $1-\eta$, take
$\delta=2\sigma\sqrt{2\ln(2M/\eta)}$, approximately $7.2\sigma$ at $M{=}16$
and $\eta{=}0.05$. No independence across candidates is required.
This loose bound controls selected-winner score shortfall only. The measured
label SE is not automatically a valid sub-Gaussian proxy. The bound does not
control thresholded-label bias near ties, finite-sample DPO convergence, or
team reward after simultaneous adaptation. The population Bradley--Terry
result remains conditional on its label model; deterministic best/worst
selection need not satisfy it. The ranking diagnostic precedes selection
and excludes oracle gaps $\le0.02$. Separately, saved training-score gaps in
the frozen split-A pool are below $0.10$ for $0/256$ joint and $6/512$
marginal pairs ($0\%/1.2\%$); none are below $0.05$, and their medians are
$0.67/0.40$. The reconstructed split-B pool gives $0/128$ and $2/256$
($0\%/0.8\%$), with medians $0.64/0.38$; none are below $0.05$.
Marginal gaps are finite-$T$ estimates, not independent-oracle margins.
Filtering saved gaps below $0.10$ would remove few pairs, but does not bound
true near-tie mislabelling. A thresholded or soft-label retrain and its
downstream policy sensitivity remain untested. \qed

\subsection{Reward Structure: Consistency, Bias, and Design}
\label{app:consistency}
Decompose the team reward as $\rew(x,y_{1:N})=\sum_j f_j(x,y_j)+g(x,y_{1:N})$, where $g$ collects every term that is not additively separable across agents (the \emph{interaction}). All statements below hold at a fixed reference teammate distribution $\polref{-i}$, with $\marg{i}$ as in Equation~(1) of the main paper.

\begin{corollary}[Additive-reward target alignment]
\label{cor:additive}
If $g\equiv0$, then for every $\polref{-i}$,
$\marg{i}(y_i\mid x)=f_i(x,y_i)$ up to a per-prompt constant.  Hence any
profile of \emph{unregularized} coordinate-wise marginal-score maximizers also
maximizes the additive team reward.  At finite DPO temperature, each policy is
instead the KL-regularized tilt in Proposition~3.3; this corollary does not
equate that finite-temperature solution with the unregularized team optimum.
\end{corollary}
\begin{proof}
By linearity, $\E_{y_{-i}\sim\polref{-i}}[\sum_j f_j]=f_i(x,y_i)+\sum_{j\ne i}\E_{\polref{j}}[f_j(x,y_j)]$, whose last term is constant in $y_i$; subtracting the baseline $b_i(x)$ leaves $f_i(x,y_i)$ up to a per-prompt constant. Since $\sum_j f_j$ separates, a profile maximizing each $f_i$ pointwise maximizes the sum, and a per-prompt constant changes no $\argmax$. \qed
\end{proof}

\begin{remark}[Interaction-reward bias]
\label{rem:interaction}
In general $\marg{i}(y_i\mid x)=f_i(x,y_i)+\bar
g_i(y_i\mid x)+\text{const}$, where
$\bar g_i=\E_{y_{-i}\sim\polref{-i}}[g(x,y_i,y_{-i})]$.  Coordinate-wise
maximizers of these averaged scores need not form a jointly optimal team:
averaging can remove compatibility information carried by particular aligned
tuples.  This provides one explanation for the code-generation boundary cell;
the experiment does not by itself identify the interaction term causally.
\end{remark}

\begin{remark}[Learned-teammate distribution shift]
\label{rem:shift}
$\marg{i}$ is anchored at $\polref{-i}$. If teammates move to $\pi_{-i}$, candidate-score contrasts shift through $\E_{\pi_{-i}}[g]-\E_{\polref{-i}}[g]$; additive teammate terms can also shift a candidate-independent constant, which does not affect rankings. The interaction contribution vanishes under additive rewards (Corollary~\ref{cor:additive}). Tracking learned-teammate rankings requires additional teammate sampling and reward calls (Section~6).
\end{remark}

\begin{remark}[Joint vs.\ marginal design]
\label{rem:design}
Read pair construction as a design for score contrasts on a finite candidate
set.  Joint tuples provide aligned observations and may leave a kernel outside
the sampled diagonal; a marginal construction re-evaluates each candidate
against $T$ teammate blocks, supplying coordinate-wise variation and reducing
the candidate-score variance at rate $1/T$.  Whether this yields a
better-conditioned selected-pair dataset depends on the candidate graph,
thresholding, and reward interactions.  The theory therefore motivates, but
does not guarantee, the observed estimator ordering.
\end{remark}

\section{Pre-specified Analyses and Corrections}
\label{app:prereg}
\begin{figure*}[t]
	\centering
	\includegraphics[width=.8\textwidth]{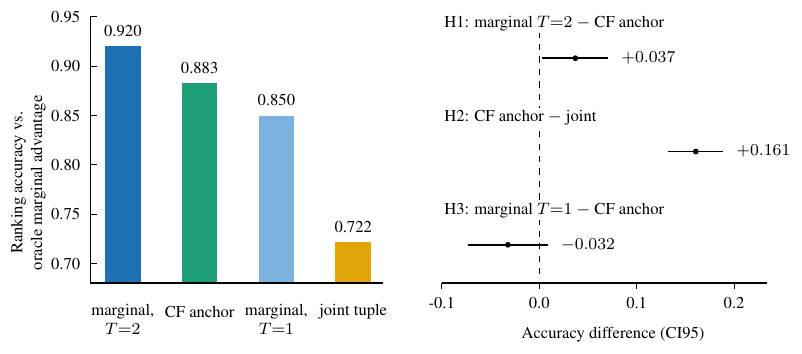}
	\caption{\textbf{Pre-specified estimator analysis} (64 fresh prompts,
		full $16{\times}16$ reward cross; prompt-level paired bootstrap, 10k).
		Primary oracle is the decontaminated complement (see text; the
		original leave-in oracle gives the same verdicts). Left: pairwise
		ranking accuracy of each construction's labels against the oracle
		marginal advantage. Right: pre-specified contrasts---H1 and H2 pass their
		frozen decision rules (CI$_{95}>0$); H3 detects no single-draw
		advantage over the CF anchor.}
	\label{fig:estimator}
\end{figure*}

The estimator analysis fixed H1--H3, 64 fresh prompts with 16 candidates, a
pairwise-accuracy metric with a 0.02 oracle-gap exclusion, and CI-based
decision rules before execution.  A later audit found two analysis issues:
the initial bootstrap used prompt--agent rows rather than prompts, and the
oracle definition allowed a label source's own teammate draws to enter its
evaluation target.  The primary analysis therefore averages agents within
prompt before resampling and uses a source-specific leave-out oracle (Figure~\ref{fig:estimator}).  These
choices avoid pseudoreplication across agents and mechanical
label--oracle correlation.

The qualitative verdict is unchanged under the original row bootstrap or the
leave-in oracle: H1 and H2 pass and H3 is null.  Under the leave-in oracle, the
ranking accuracies are $0.936/0.895/0.863/0.774$ for marginal-$T2$/anchor/
marginal-$T1$/joint.  Table~\ref{tab:estimator-full} reports both oracle variants plus correlation
and RMSE for the leave-in finite-sample target.

\begin{table*}[t]
\centering
\caption{Estimator analysis, full metrics (64 fresh prompts, 16 candidates per
agent, full $16{\times}16$ reward cross; artifact
\texttt{r3/estimator\_v2}). Pairwise ranking accuracy is the pre-specified
metric under both oracles; Pearson correlation and RMSE against the
finite-sample oracle marginal are reported under the original leave-in
oracle. Complement oracles use source-specific exclusions, so leave-in
Pearson/RMSE provide a shared finite-pool target for those secondary metrics.}
\label{tab:estimator-full}
\small
\begin{tabular}{lcccc}
\toprule
 & \multicolumn{2}{c}{Ranking accuracy} & \multicolumn{2}{c}{Leave-in oracle} \\
\cmidrule(lr){2-3}\cmidrule(lr){4-5}
Label source & Complement (primary) & Leave-in (original) & Pearson $r$ & RMSE \\
\midrule
Joint tuple & 0.722 & 0.774 & 0.624 & 0.129 \\
CF anchor & 0.883 & 0.895 & 0.839 & 0.112 \\
Marginal $T{=}1$ & 0.850 & 0.863 & 0.778 & 0.116 \\
Marginal $T{=}2$ & 0.920 & 0.936 & 0.909 & 0.074 \\
\bottomrule
\end{tabular}
\end{table*}

\begin{figure}[t]
	\centering
	\includegraphics[width=\columnwidth]{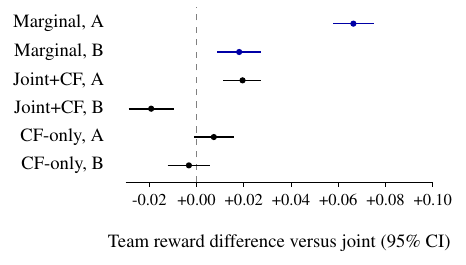}
	\caption{\textbf{Original-pool contrasts against joint DPO.} Marginal,
		joint+CF, and CF-only; revised prompt-cluster CIs condition on three
		trained seeds. Each prompt mean uses four samples. The reconstructed
		B marginal--joint null is reported separately.}
	\label{fig:forest}
\end{figure}

\section{Pre-specified Gates, Diagnostics, and Development Evidence}
\label{app:gates}
Table~\ref{tab:gates} lists the fixed gates, numeric rules, outcomes, and
artifact paths; Table~\ref{tab:e2} reports the diagnostic that did not support MADPO-CF's proposed
credit-repair mechanism at either model scale.  The joint$+$CF combination
beat its components on split A but reversed on split B, so we draw no
combination-effect claim.  Small, single-seed synthetic pilots informed data
construction and remain in the release as development records, not empirical
evidence for the paper's claims.

\begin{table*}[t]
\centering
\caption{Frozen credit diagnostic (fixed before any outcome was seen; thresholds in the frozen spec) applied to the joint$+$CF vs.\ joint checkpoints at both scales. Cells show CF / J. Support required ranking-accuracy gap $\geq 0.10$ with positive CI, contributor-punished $\leq 0.35$ with $\geq 0.10$ margin, and free-rider $\leq 0.45$ with $\geq 0.10$ margin. The pre-specified rule refutes the credit-repair claim at both scales.}
\label{tab:e2}
\footnotesize
\begin{tabular}{lccccc}
\toprule
Scale & $n$ probes & Rank acc. & Contrib.\ punished & Free-rider & Verdict \\
\midrule
0.5B (preflight, CI90) & 226 & 0.619 / 0.491 & 0.323 / 0.345 & 0.422 / 0.371 & REFUTED \\
1.5B (final, CI95) & 211 & 0.773 / 0.773 & 0.227 / 0.227 & 0.506 / 0.598 & REFUTED \\
\bottomrule
\end{tabular}
\end{table*}
\begin{table*}[t]
\centering
\caption{Pre-specified gates ledger. Every gate's rule was fixed numerically
before the corresponding runs; outcomes are reported regardless of direction.
The artifact column gives the JSON location in the released archive, relative
to its root: \texttt{b05/}~$=$~\texttt{block05/results\_b05/},
\texttt{r3/}~$=$~\texttt{round3/results\_r3/}.}
\label{tab:gates}
\footnotesize
\resizebox{\textwidth}{!}{%
\begin{tabular}{lllll}
\toprule
Gate & Pre-specified rule & Outcome & Consequence & Artifact \\
\midrule
C0 harness (MBPP) & 100\% valid, p95 $\leq$ 30s, timeouts $\leq$ 2\% & PASS & coding branch opened & \texttt{b05/c0} \\
W0 yield (TLDR) & $\sigma \geq 0.05$, yield $\geq$ 15\%, per-agent $\geq$ 8\% & PASS & construct & \texttt{b05/w0} \\
W1 construct (TLDR) & $\geq$ 192 CF pairs, no agent $<$ 30\% & PASS & smoke & \texttt{b05/w1} \\
W2 smoke (TLDR) & $\Delta \geq 0.02$, wins $\geq 2/3$, CI90 $> 0$ (both contrasts) & PASS & Block 1 (writing) & \texttt{b05/w2\_*} \\
M0 yield (MBPP, 0.5B) & $\sigma \geq 0.05$, yield $\geq$ 12\% & FAIL ($\sigma{=}0$) & coding killed & \texttt{b05/m0} \\
M0 yield (MBPP, 1.5B) & same & FAIL ($\sigma{=}0$) & coding killed at scale & \texttt{r3/m0\_1p5b} \\
A0 machinery (no caps, no EOS) & simplest passing cell wins & PASS (selected) & Block 1 runs bare & \texttt{b05/abl\_A0\_tldr} \\
A1 machinery (caps 64/128/256) & same family & PASS & not selected & \texttt{b05/abl\_A1\_tldr} \\
A2 machinery (EOS supervision) & same family & PASS & not selected & \texttt{b05/abl\_A2\_tldr} \\
A3 machinery (caps $+$ EOS) & same family & PASS & not selected & \texttt{b05/abl\_A3\_tldr} \\
Credit diagnostic (0.5B) & pre-specified thresholds (Table~\ref{tab:e2}) & REFUTED & credit-repair claim dropped & \texttt{block05/e2l.json} \\
Credit diagnostic (1.5B) & same & REFUTED & refutation replicated at scale & \texttt{block1/e2f.json} \\
Estimator plan H1 & CI$_{95} > 0$ (frozen rule) & PASS & mechanism claim admitted & \texttt{r3/estimator\_v2} \\
Estimator plan H2 & CI$_{95} > 0$ (frozen rule) & PASS & mechanism claim admitted & \texttt{r3/estimator\_v2} \\
Estimator plan H3 (control) & CI$_{95}$, budget-matched & NULL & variance-reduction reading & \texttt{r3/estimator\_v2} \\
\bottomrule
\end{tabular}}
\end{table*}

\section{Why Better Labels Do Not Always Win}
The unselected-anchor diagnostic and the CF training stream differ. The former
uses one unselected reference teammate; its candidate score is unbiased before
selection and its realized ordering is anchor-dependent. The latter selects
four anchors at reward-rank positions spanning the sorted tuple pool, then
filters two swaps per agent and anchor by a $0.5\hat\sigma$ threshold.
Reference origin does not guarantee an unbiased score after reward-based
anchor selection. MADPO-CF additionally mixes a large intervention stream with
one joint pair per prompt and reaches a different update cap. These differences
prevent attributing its sign flip solely to anchor-conditioned variance (Figure~\ref{fig:forest}).
H3 detects no single-draw diagnostic advantage over the unselected anchor;
it does not establish equivalence or explain the training outcome by itself.

\textbf{Label/loss control (Section 5.2).}
For every frozen joint pair, the control uses the stored winner/loser token ids
in separate per-agent DPO losses. Each agent receives 256 pairs and 384 updates
on A, matching the original joint and marginal arms. On A, control minus joint
is $+0.002$ $[-0.005,+0.009]$, whereas marginal minus control is $+0.064$
$[+0.057,+0.072]$. This supports a construction benefit beyond changing the loss (Table~\ref{tab:losscontrol}).
The B control uses a reconstructed pool (offset 576, 128 prompts), so all three
arms were trained on that pool for 192 updates. Joint/control/marginal means
are $0.75261/0.75364/0.75450$. Control minus joint is $+0.00104$
$[-0.00692,+0.00899]$; marginal minus joint is $+0.00189$
$[-0.00690,+0.01070]$; marginal minus control is $+0.00085$
$[-0.00778,+0.00960]$. These B contrasts are inconclusive. The reconstructed
joint baseline is distinct from the original B baseline ($0.719$) and must not
be substituted into Table~2 of the main paper's original-pool comparison.

\begin{table*}[t]
\centering
\caption{\textbf{Loss control on comparable pools.} A uses the original construction; B uses a reconstructed pool. Reference means average the same three pre-training seeds. CIs resample prompts conditional on checkpoints. All B deltas use the displayed reconstructed joint baseline.}
\label{tab:losscontrol}
\small
\begin{tabular}{llccc}
\toprule
Pool & Arm & Reward & $\Delta$ vs.\ same-pool joint & M$>$J seeds \\
\midrule
A original & Reference & 0.665 & --- & --- \\
A original & Joint & 0.741 & --- & --- \\
A original & Joint labels + per-agent loss & 0.744 & +0.002 [-0.005,+0.009] & --- \\
A original & Marginal & 0.808 & +0.066 [+0.058,+0.075] & 3/3 \\
\midrule
B reconstructed & Reference & 0.670 & --- & --- \\
B reconstructed & Joint & 0.7526 & --- & --- \\
B reconstructed & Joint labels + per-agent loss & 0.7536 & +0.0010 [-0.0069,+0.0090] & --- \\
B reconstructed & Marginal & 0.7545 & +0.0019 [-0.0069,+0.0107] & 2/3 \\
\bottomrule
\end{tabular}
\end{table*}
Table~\ref{tab:armmap} maps each arm to its standalone reward calls, retained
pairs and training loss.

\begin{table*}[t]
\centering
\caption{\textbf{Construction-to-training map} for $N{=}2$ and $M$ candidates per agent. Let $d_i=\Delta_i(y_i^w)-\Delta_i(y_i^\ell)$, $\ell_J=-\log\sigma(\beta\sum_i d_i)$, and $\ell_i=-\log\sigma(\beta d_i)$. Calls are standalone team-reward evaluations per prompt, before reuse; diagnostics and unused streams are excluded. Pair counts are maximum retained pairs per prompt before filtering.}
\label{tab:armmap}
\footnotesize
\begin{tabular}{llll}
\toprule
Arm & Team-reward calls & Pairs / selection & Loss \\
\midrule
MADPO-J & $M$ & one best/worst tuple pair & $\ell_J$ \\
Joint labels + per-agent loss & $M$ & same tuple pair inherited by both agents & separate $\ell_i$ \\
CF-only & $M+4\cdot2\cdot2=M+16$ & up to 16 thresholded anchor-swap pairs & per-agent $\ell_i$ \\
MADPO-CF & $M+16$ & joint pair + CF stream & $\ell_J+$ per-agent $\ell_i$ \\
Marginal ($T$ draws) & $2MT$ & up to one best/worst pair per agent & separate $\ell_i$ \\
Marginal ($T{=}1$ control) & $2M$ & same per-agent rule, one shared teammate & separate $\ell_i$ \\
\bottomrule
\end{tabular}
\end{table*}

\textbf{Label staleness under trained teammates.}
We froze one candidate pool (32 held-out prompts, 16 reference candidates per
agent, construction settings) and re-labelled it with the trained teammates of
each run: for every candidate we recomputed the marginal score with $T{=}4$
draws from the reference pool, from a second independent reference draw (the
ceiling), and from the fine-tuned teammates. Table~\ref{tab:staleness} reports
the result.
Staleness tracks how far the teammate moves, not the construction. The
long-summary agent's partner (the short-role agent) moves from 156 to 258--262
characters, and the ranking of its 16 candidates is essentially replaced
($\rho=0.02/-0.01/0.02$ across the three marginal seeds against a
reference--reference ceiling of $0.77$; identical best candidate in
$3/6/3\%$ of prompts). The short-summary agent's partner moves only from 446 to
400--460 characters, and its ranking is untouched ($\rho=0.97$ at a $0.97$
ceiling; identical winner in $88/88/84\%$; identical best-vs-worst pair in
$75\%$). The joint arm shows the same asymmetry.
This is an endpoint test after one offline fine-tuning round, using $T{=}4$
for re-labelling rather than the construction's $T{=}2$; it does not determine
when drift starts. Both methods use fixed data, but drift can influence their
objectives and learned teams differently. The labels therefore need not rank
candidates for the final teammate distribution. Keeping them current would
require additional reward calls (Remark~A.6).

\begin{table*}[t]
\centering
\caption{\textbf{Label staleness under trained teammates.} 32 held-out
prompts, $T{=}4$ teammate draws. $\rho$ is the Spearman correlation between
the reference labels and the re-labelled scores; \emph{ceiling} is the same
quantity for two independent reference draws; \emph{winner} is the fraction of
prompts whose best candidate is unchanged; \emph{partner} is the teammate's
mean output length (characters) before and after training.}
\label{tab:staleness}
\small
\begin{tabular}{llccccc}
\toprule
Checkpoint & Agent & $\rho$ & Ceiling & Winner & Pair & Partner \\
\midrule
Marginal, seed 42 & short & 0.97 & 0.97 & 88\% & 75\% & 446 $\to$ 435 \\
                  & long  & 0.02 & 0.77 & 3\%  & 3\%  & 156 $\to$ 258 \\
Marginal, seed 43 & short & 0.97 & 0.97 & 88\% & 75\% & 446 $\to$ 460 \\
                  & long  & $-0.01$ & 0.77 & 6\% & 6\% & 156 $\to$ 262 \\
Marginal, seed 44 & short & 0.97 & 0.97 & 84\% & 75\% & 446 $\to$ 400 \\
                  & long  & 0.02 & 0.77 & 3\%  & 3\%  & 156 $\to$ 262 \\
Joint, seed 42    & short & 0.95 & 0.97 & 88\% & 72\% & 446 $\to$ 294 \\
                  & long  & $-0.03$ & 0.77 & 3\% & 3\% & 156 $\to$ 268 \\
\bottomrule
\end{tabular}
\end{table*}

\textbf{Writing-quality metrics beyond length.}
Our training reward is a length-profile score, so it cannot by itself show that
the team writes well. We therefore score the same held-out prompts with the
three TLDR summarization metrics of Liu et al.: \emph{structural
wellness} (length ratio and unique-word ratio, both excluding stopwords),
\emph{style consistency} (Jaccard similarity of the two vocabularies, capped at
$0.03$ in their reward), and \emph{logical coherence} (transition words across
12 categories, rewarded as $\min(0.6\log(n{+}1),1)$).
We generate four team outputs for each of 64 held-out prompts from the
reference team, the joint checkpoint and the marginal checkpoint, and score
every pair (Table~\ref{tab:quality}).
Two conclusions follow.
First, against the joint arm there is no detected difference in style
consistency ($+0.002$, CI$_{95}$ $[-0.007,+0.010]$) or
length-normalized transition density ($-0.064$, $[-0.258,+0.130]$), and it
raises the share of the long summary's vocabulary that the short summary does
not already contain ($+0.031$, $[+0.016,+0.047]$).
Second, the raw coherence gain ($+0.071$ on their reward) is mediated by
length: once transition categories are counted per 100 words the difference
disappears, and both trained arms sit mildly above the reference team
($+0.25$ and $+0.32$ categories per 100 words).
The structural gap is the one that is large: the joint arm's long-role agent
collapses to 283 characters, putting its length ratio ($1.11$) below the
$1.6$--$3.2$ band, whereas the marginal arm keeps 411 characters and a ratio of
$1.70$.
These procedural approximations measure discourse markers and lexical overlap.
Coverage and faithfulness require the separate content evaluations below.

\begin{table*}[t]
\centering
\caption{\textbf{Writing quality under the three TLDR metrics of
Liu et al..} 64 held-out prompts, 4 samples each, paired prompt-level
bootstrap. $\Delta$ is marginal minus joint; $^{*}$ marks a CI$_{95}$ that
excludes zero. The new-vocabulary share is the fraction of the long summary's
content words absent from the short one (length-free complementarity);
coherence per 100 words normalizes the transition-category count by length.}
\label{tab:quality}
\small
\begin{tabular}{lcccc}
\toprule
Metric & reference & joint & marginal & $\Delta$ (M$-$J) \\
\midrule
Structural wellness reward & 0.609 & 0.197 & 0.514 & $+0.316^{*}$ \\
\quad length ratio & 3.22 & 1.11 & 1.70 & $+0.59^{*}$ \\
\quad unique-word ratio & 2.89 & 1.01 & 1.55 & $+0.54^{*}$ \\
Style consistency (Jaccard) & 0.069 & 0.095 & 0.097 & $+0.002$ \\
Logical-coherence reward & 0.635 & 0.704 & 0.775 & $+0.071^{*}$ \\
\quad categories per 100 words & 2.58 & 2.89 & 2.83 & $-0.064$ \\
New-vocabulary share & 0.895 & 0.817 & 0.849 & $+0.031^{*}$ \\
Short-summary length (chars) & 153 & 271 & 257 & $-14.8^{*}$ \\
Long-summary length (chars) & 423 & 283 & 411 & $+127.8^{*}$ \\
\bottomrule
\end{tabular}
\end{table*}

\textbf{Blind LLM-judged content scores.}
Procedural metrics cannot see coverage or faithfulness, so a blind judge
(Qwen2.5-7B-Instruct, greedy decoding) scored each team output on three 1--5
scales: \emph{coverage} (key points of the post present across the pair),
\emph{faithfulness} (claims supported by the post), and
\emph{complementarity} (the long part adds information beyond the short one
without contradicting it). The judge sees the post and both summaries, never
the arm label.
Table~\ref{tab:judge} reports the result: the marginal arm is ahead of the joint
arm on all three scales (coverage $+0.18$, faithfulness $+0.06$,
complementarity $+0.26$, all CIs excluding zero), with no detected
joint--reference difference on any of the three scales.
The judge is not immune to verbosity: its mean score rises by $0.07$ per 100
characters, and adjusting for length shrinks the marginal-over-joint gap from
$+0.17$ to $+0.13$ without removing it.
These scores concern the split-A seed-42 checkpoints only. Split-half reliability across the four samples is
$0.35$--$0.62$ (Spearman--Brown), so individual prompt scores are noisy even
though the arm-level means separate. This is one 7B evaluator. The human study
below corroborates the direction of coverage and complementarity preferences,
but its inter-annotator agreement is not a judge--human reliability estimate.
Neither these scores nor an inconclusive difference establishes equivalence.

\begin{table*}[t]
\centering
\caption{\textbf{Blind 7B-judge scores (1--5) for the three arms.} 64 held-out
prompts, 4 samples each; paired prompt-level bootstrap. $\Delta$ is marginal
minus joint, with the length-adjusted mean-score contrast in the last row
(OLS with the pair's mean length as a covariate).}
\label{tab:judge}
\small
\begin{tabular}{lcccc}
\toprule
 & reference & joint & marginal & $\Delta$ (M$-$J) \\
\midrule
Coverage & 4.20 & 4.20 & 4.38 & $+0.18$ $[+0.11,+0.25]$ \\
Faithfulness & 4.86 & 4.85 & 4.91 & $+0.06$ $[+0.01,+0.12]$ \\
Complementarity & 3.52 & 3.45 & 3.71 & $+0.26$ $[+0.19,+0.34]$ \\
Mean of the three (raw) & 4.19 & 4.17 & 4.33 & $+0.17$ \\
Mean of the three (length-adjusted) & --- & $-0.02$ & $+0.11$ & $+0.13$ \\
\bottomrule
\end{tabular}
\end{table*}

\textbf{Human evaluation.}
One expert, blind to arm identity with randomized left/right presentation,
compared the seed-42 marginal and joint checkpoints on the first 100 held-out
prompt indices, using sample 0. The first 64 overlap the LLM-judge evaluation;
36 use additional generated outputs. A second annotator independently
re-rated 20 randomly selected pairs.
Each pair was scored on the same three criteria on a five-point scale
(A much better, A slightly better, about the same, B slightly better, B much
better); a tie was permitted because many pairs differ only in structure.
Table~\ref{tab:human} reports the signed scores ($+2$ = the marginal pair is
much better, $-2$ = much worse).
The main annotator gives 53 complementarity wins, 33 ties, and 14 losses for
marginal (79\% among decided cases); coverage has 40 wins, 48 ties, and 12
losses (77\% among decided). Faithfulness is inconclusive, with 99 valid
ratings. Overall forced-choice preference is 69 of 100 prompts
(exact binomial $p=1.8\times10^{-4}$).
Reliability: the annotator re-rated five repeated pairs identically on all
three criteria (100\%), and the second annotator's 20-pair overlap gives
exact agreement of 70\%/80\%/80\% with quadratic-weighted
$\kappa=0.77/0.83/0.85$.
The main preference estimate comes from one annotator; the second supplies an
agreement check on 20 pairs. The intervals condition on those raters and
checkpoints. Absolute 1--5 ratings were left empty, so no Krippendorff
$\alpha$ is available. Five identical repeat judgments provide only a small
self-consistency check; these data do not validate all seeds or the new
judge-reward checkpoints.

\begin{table*}[t]
\centering
\caption{\textbf{Human evaluation} (one expert, 100 pairs; a second annotator
re-rated 20). Signed score on a $-2\ldots+2$ scale, positive = the marginal pair
is better. $\kappa$ is the quadratic-weighted agreement with the second annotator on the
20-pair overlap. Faithfulness has 99 valid main ratings; the other criteria
have 100. Decided is the fraction without a tie.}
\label{tab:human}
\small
\begin{tabular}{lccccc}
\toprule
Criterion & Mean & CI$_{95}$ & Decided & Of decided, M better & $\kappa$ \\
\midrule
Coverage & $+0.30$ & $[+0.15,+0.45]$ & 52\% & 77\% & 0.77 \\
Faithfulness & $+0.04$ & $[-0.10,+0.18]$ & 49\% & 53\% & 0.83 \\
Complementarity & $+0.45$ & $[+0.28,+0.61]$ & 67\% & 79\% & 0.85 \\
Overall (two-way) & 69\% & [60\%,78\%] & 100\% & 69\% & --- \\
\bottomrule
\end{tabular}
\end{table*}

\textbf{How label accuracy scales with $T$, and why common draws matter.}
We re-ran the label test on 64 held-out prompts with 16 candidates per agent and
8 \emph{independent} teammate draws reserved for the oracle, so that no label is
scored against its own draws.
Accuracy improves through $T{=}8$: with common draws
0.868/0.895/0.923/0.936 for $T{=}1/2/4/8$ (Table~\ref{tab:estimator_t}),
against 0.750 for joint tuples.
The displayed label SE is computed as estimated $\sigma/\sqrt T$
(0.125/0.088/0.062/0.044), so its exact scaling follows from the formula.
Accuracy increases by $0.027$ from 1 to 2 draws, $0.028$ from 2 to 4, and
$0.013$ from 4 to 8; uncertainty for these increments is not estimated.
We use $T{=}2$ as a low-cost operating point, without claiming saturation or
a downstream optimum. The T=1 training control uses a new candidate pool;
comparison with the original T=2 run does not isolate the effect of T.
Independent per-candidate draws are uniformly worse at the same $T$
(0.754/0.801/0.834/0.867), even though each label then has the same variance.
The reason is that ranking depends on the variance of a candidate
\emph{difference}: with common draws that difference's standard error is about
$0.48\times$ the independent one (0.088 vs.\ 0.183 at $T{=}1$), because two
candidates scored against the same teammate block have correlated rewards
($\rho\approx0.77$).
Proposition~3.3's $O(1/T)$ statement therefore bounds the label, and the paired
design additionally protects the ranking; the joint-versus-marginal-$T{=}1$ gap
is mostly this common-draw effect rather than averaging.

\begin{table*}[t]
\centering
\caption{\textbf{Label accuracy and Monte-Carlo error by $T$} (64 held-out
prompts, 16 candidates per agent, oracle from 8 independent teammate draws---a
different oracle than the estimator table, hence the small shift in absolute
accuracy; pairwise accuracy excluding oracle gaps $\leq 0.02$, mean over 5
replicate draws). The label SE is $\sigma/\sqrt{T}$ with $\sigma$ estimated per candidate
from all 16 teammate draws; the difference SE is the standard error of a
candidate pair's label difference.}
\label{tab:estimator_t}
\small
\begin{tabular}{lccccc}
\toprule
Construction & Accuracy & Label SE & Accuracy & Difference SE & Difference SE \\
 & (common) & & (independent) & (common) & (independent) \\
\midrule
Joint & 0.750 & --- & --- & --- & --- \\
$T{=}1$ & 0.868 & 0.125 & 0.754 & 0.088 & 0.183 \\
$T{=}2$ & 0.895 & 0.088 & 0.801 & 0.062 & 0.129 \\
$T{=}4$ & 0.923 & 0.062 & 0.834 & 0.044 & 0.092 \\
$T{=}8$ & 0.936 & 0.044 & 0.867 & 0.031 & 0.065 \\
\bottomrule
\end{tabular}
\end{table*}

\textbf{Role-based HumanEval cell.}
164 HumanEval problems with 82 role-pairs, one per agent; measured interaction
share $0.015$, base $0.017$, seven joint and seven marginal training pairs after
filtering. The marginal arm is ahead by $+0.106$ (CI$_{95}$ $[+0.069,+0.147]$,
3/3 seeds, 48 evaluated pairs). We treat it as an under-powered semantic check
of the loose-coupling prediction, not as a code-generation claim.

\textbf{A human-reference, non-additive reward: attempted design.}
The natural request is a cell that is both human-preference-derived and clearly
non-additive. We built one on the same prompts:
$R = 0.4\,\mathrm{ROUGE\text{-}L}(\text{short},\text{human TL;DR})
+ 0.4\,\mathrm{ROUGE\text{-}L}(\text{long},\text{human TL;DR})
+ 0.2\,(1-\mathrm{Jaccard})$, where the human TL;DR ships with the dataset and
the Jaccard term depends jointly on the two summaries.
Before any training it failed our own design gate: global reward dispersion
$0.043$ (gate $0.05$) and interaction share $0.040$ $[0.034,0.047]$.
The reason is visible in the components: the complementarity term saturates
($1-\mathrm{Jaccard}=0.938\pm0.044$ for every candidate pair, because a short and
a long summary of the same post rarely share vocabulary), while the
reference-based quality terms are low-SNR at 1.5B ($\mathrm{ROUGE\text{-}L}$
$0.07$--$0.09$ with sd $0.05$--$0.08$).
Re-weighting does not repair this: the interaction is the least variable
component, so up-weighting it lowers dispersion further.
We retain this failed design without further reward reweighting. It does not
supply the intended coupled content-reward test; the subsequent experiment
instead uses an LLM judge as the construction oracle.

\textbf{An LLM-judged, non-additive content reward.}
The cheap reference-based construction failed its design gate
($\sigma_R=0.043$, interaction share $0.040$), so we built the cell with the
blind 7B judge as the construction reward:
$R=(\text{coverage}+\text{faithfulness}+\text{complementarity})/15$, a
team-level rubric score whose complementarity term depends on both agents.
The evaluator was not fitted to the human annotations collected here; the
human--human $\kappa$ values above do not measure judge--human agreement.
On 8 probe prompts it clears every gate ($\sigma_R=0.072$, non-zero spread
$100\%$, interaction share $0.247$, deterministic on re-scoring), and the
full 128-prompt construction measures $\sigma_R=0.092$ with
$126/974/246$ joint/CF/marginal pairs.
The $M{=}16$ construction ran out of memory on long prompts, so this cell uses
$M{=}8$. In-process evaluation also left insufficient memory for training's
backward pass. We therefore train the 1.5B LoRA policies without the judge
resident and evaluate with the 7B judge in a separate process, as recorded in
the October run log.
All six checkpoints use 378 updates; the marginal construction uses $T{=}2$.
Evaluation scores 128 held-out prompts, averaging $S{=}2$ independently
generated team outputs per prompt with the same 7B judge. Under the original rubric, joint reaches
$0.8920$ and marginal $0.9034$: $\Delta=+0.0114$, prompt-cluster
CI$_{95}$ $[+0.0051,+0.0174]$, 3/3 seeds. The older output fields named
\texttt{t1/t2} denote evaluation sample counts, not construction T or
communication turns. Their first-sample-only estimate is not an independent
training experiment.
A separate seed-42 sensitivity check regenerates outputs from the joint and
marginal checkpoints on 128 prompts, with two team samples per prompt.
The original rubric gives $+0.0086$ with 58/128 prompts favoring marginal;
permuting the criteria and requested JSON-field order at identical wording
gives $+0.0021$ (33/128); a reworded rubric gives $-0.0010$ (12/128).
Original and reworded rubrics score the same generated outputs in one run;
the order-only check regenerates using the same decoding seeds. These are
single-seed sensitivity checks, not three-seed replications. Only aggregate
scores are saved, so paired confidence intervals cannot be recomputed from
these records. The three-seed result under the original rubric remains
positive, but a rubric-robust content-quality advantage is not established;
neither is equivalence or a null at this coupling. The judge is distinct
from the policies and blind to arm labels, but construction and evaluation
share it, limiting external validation. The original-rubric positive result
at share $0.247$ is inconsistent with the proposed high-share no-decisive-win
prediction; rubric sensitivity does not turn it into a supporting null.
Candidate count, reward scale and training data also differ from the
length-reward cells; the reference team was not evaluated here and the human
ratings above concern different checkpoints. Adverse code Pass@1 and 1.5B
judging results preclude any general ``never loses'' claim.

\textbf{Budget-matched controls and seed robustness.}
Two further controls address the cost objection directly.
First, the T=1 arm in Section~5.2 uses one call per candidate score,
but a joint call labels both agents; here we equalise total calls per prompt.
Joint tuples with $M{=}32$ candidates consume 32 team evaluations per prompt,
exactly as a marginal construction with $M{=}16$ candidates and one draw per
candidate ($2\times16$).
On that fixed budget the marginal arm reaches $0.781$ and joint $0.693$,
i.e.\ paired $\Delta=+0.087$, CI$_{95}$ $[+0.079,+0.096]$, 3/3 seeds
(Table~\ref{tab:budget}).
The arms use separate constructions; this matches total reward-query cost,
not candidate-generation cost or construction randomness. It is one favorable
allocation comparison, not a general budget-optimality result.
Second, we trained three additional seeds for both arms on the frozen split-A
pool (six in total).
The contrast stays positive on every seed: seed means
$+0.087/+0.093/+0.020/+0.020/+0.023/+0.123$, i.e.\ a seed-mean effect of
$+0.061$ with a crossed seed/prompt CI$_{95}$ of $[+0.027,+0.095]$ and a one-sided
sign test of $p=0.016$ over the six seeds.
Table~2 of the main paper retains the original three-seed point estimates with corrected
prompt-cluster intervals. The six-seed check uses the same frozen pool.

\begin{table*}[t]
\centering
\caption{\textbf{Budget controls and seed robustness.} Frozen data within each comparison; the T=1 and M=32 controls use additional constructions, not the original T=2 pool. The first two intervals use prompt-cluster resampling; the six-seed interval crosses seed and prompt resampling. All contrasts are marginal minus joint.}
\label{tab:budget}
\small
\begin{tabular}{llcccc}
\toprule
Budget & Arms & Joint & Marginal & $\Delta$ (M$-$J) [CI$_{95}$] & seeds \\
\midrule
Per candidate & joint $M{=}16$ / marginal $M{=}16$, $T{=}1$ & 0.662 & 0.781 & \textbf{+0.119 [+0.109, +0.129]} & 3/3 \\
Total calls (32/prompt) & joint $M{=}32$ / marginal $M{=}16$, $T{=}1$ & 0.693 & 0.781 & \textbf{+0.087 [+0.079, +0.096]} & 3/3 \\
Six seeds & original $M{=}16$, marginal $T{=}2$ & 0.744 & 0.805 & +0.061 [+0.027,+0.095] & 6/6 \\
\bottomrule
\end{tabular}
\end{table*}

\textbf{Cost accounting.}
Per prompt with $M{=}16$ candidates and $N{=}2$ agents, the frozen constructions issue: joint tuples $M{=}16$ team evaluations (one per aligned tuple, each labelling both agents); CF anchors $M{=}16$ joint evaluations plus $4$ anchors $\times\,2$ agents $\times\,2$ swaps $=16$ intervention evaluations, $32$ in total; marginal $T{=}1$ $NMT=32$; marginal $T{=}2$ $NMT=64$.
For 256 training prompts these standalone label-construction budgets are
4096/8192/8192/16384 calls for joint/CF/T1/T2; for 128 prompts they are
2048/4096/4096/8192. The shared implementation constructs several streams
together, so these arm-specific budgets exclude unused streams and diagnostic
grids. The equal-total-query control above gives both arms 8192 calls over
256 prompts. Joint generates twice as many candidates in that comparison.
The original shared split-B pass took $0.37$ GPU-h. Matching optimizer updates
does not establish equal elapsed compute; CF-stream arms also reach a larger
cap than joint and marginal in the original experiments.

\subsection{Exploratory sensitivity to the split-B construction}
\label{app:construct_rep}
The original split-B result conditions on one 128-prompt construction.
The reconstructed offset-576 pool gives the three-arm null reported above.
Two additional pools use offsets 512 and 640, with seeds 42/43/44.
An audit found that adjacent training slices share 64 prompts, and offset 640
trains on the first 64 prompts of the original B evaluation slice (rows
704--767). These are overlapping constructions, not disjoint replications.
The original offset-640 full-slice evaluation is therefore contaminated.
For a corrected, explicitly post-hoc sensitivity check, Table~\ref{tab:construct}
uses only the common 192 prompts at rows 768--959, unseen in all three pools.
This removes observed training/evaluation overlap without creating a new
prospectively selected test set.

\begin{table*}[t]
\centering
\caption{\textbf{Exploratory construction sensitivity.} Overlapping 128-prompt
training constructions, 3 seeds each, re-scored on the same 192 evaluation
prompts unused by any of them. $\Delta$ is marginal minus joint; CIs use
prompt-cluster resampling conditional on checkpoints. These are not three
independent samples of training prompts.}
\label{tab:construct} 
\small
\begin{tabular}{lcccc}
\toprule
Construction & Joint & Marginal & $\Delta$ [CI$_{95}$] & M$>$J \\
\midrule
offset 512 & 0.726 & 0.779 & $+0.053$ $[+0.044,+0.063]$ & 3/3 \\
offset 576 (rebuilt) & 0.751 & 0.756 & $+0.005$ $[-0.005,+0.015]$ & 1/3 \\
offset 640 & 0.742 & 0.739 & $-0.002$ $[-0.012,+0.007]$ & 2/3 \\
\bottomrule
\end{tabular}
\end{table*}

The effect ranges from $-0.002$ to $+0.053$ on this common subset. We do not
bootstrap these overlapping pools as independent construction units or infer
a positive population construction effect from them. Only offset 512 has a
positive conditional interval; the other two are inconclusive. The
full 256-prompt reconstructed B comparison is clean for offset 576 and is
reported separately above. Six-seed support on A remains conditional on its
original construction; it does not establish construction-level robustness.

\section{Cross-Task Campaign: Analysis Plans, Gates, and Corrections}
\label{app:crosstask}
The main paper reports the cross-task campaign as bounded evidence for a
candidate moderator; Table~\ref{tab:inventory} lists each cell's frozen pair
counts and untrained reference score.  Each extension had a pre-execution analysis plan
specifying gates, arms, decision metrics, and outcome-to-claim mappings.  The
plans, amendments, correction records, and parity-checkpoint evaluations ship
with the artifact release.

\textbf{CoopHumanEval.}
The gate (dispersion $\sigma\geq0.05$, intervention yield $\geq15\%$,
per-agent share $\geq8\%$) passed with $\sigma=0.205$ and $22.3\%$ yield.
The frozen artifact contains 50 joint and 67 marginal pairs over 66 training
problems.  An initial launch used equal epochs rather than equal updates and
was stopped before completion.  A subsequent audit found that parallel
per-agent batching had also been omitted from epoch calculations across the
extension campaigns: realized marginal/joint updates were $72/150$ for code,
$118/236$ and $174/194$ for judging.  We reran the marginal arms to exact
parity; Table~3 of the main paper uses those reruns.  Under parity, the earlier code reversal
becomes a null.  Original runs remain available but are not primary evidence.

\textbf{UltraFeedback.}
A first 1.5B judging design failed its reward-spread gate.  A revised
reasoning-plus-verdict format passed (spread on $100\%$ of prompts, $35\%$
verdict flip-rate), but the trained 1.5B panels remained near chance under
fresh evaluation; training-time lifts up to $+0.19$ did not survive fresh
sampling.  The 7B run required zero-shot panel accuracy of at least
$0.60$ (measured $0.687$) and used 194 updates per arm.  Marginal led 3/3 seeds
but its interval spanned zero and the sign was unstable under
re-evaluation; the revised prompt-cluster contrast also remains inconclusive.

\textbf{Coupling diagnostic.}
The grid-ANOVA interaction-share diagnostic (fresh reference candidates, full
$8\times8$ reward grids, residual variance share after an additive fit) was
defined and measured \emph{after} the initial training campaigns.  It can
organize or explain the observed cells, but cannot confirm a general moderator.
Measured values with prompt-bootstrap CI$_{95}$ (10k resamples over per-prompt sums of squares, released per prompt): judging $0.000$ $[0.000, 0.000]$ (54 prompts), summarization $0.132$ $[0.116, 0.149]$ (64 prompts), code $0.188$ $[0.102, 0.282]$ (12 of 16 problems with nonzero grid variance).
Both coupled tasks exclude zero, but the code-vs-summarization ordering is only
directional (bootstrap $P=0.90$) and their intervals overlap.
Because the share is a variance fraction, it is not invariant to reference-policy competence: for a fixed reward the interaction share shifts with base per-agent accuracy, so the same reward structure can read as more or less coupled at different competence levels---a further reason we treat any numerical cutoff between the loose and coupled
cells as descriptive, not predictive.

\textbf{Prospective analyses.}
Three further cells had predictions locked before any training.
Keyword-split summarization reuses TL;DR prompts but gives the two agents disjoint keyword-coverage targets, then scores the assembled pair by whether the requested keywords are covered in the appropriate role.
Its measured interaction share is $0.001$; the locked prediction favored
marginal construction, and the observed contrast matched it ($+0.032$,
CI$_{95}$ $[+0.015,+0.049]$).  Separately, a locked variance prediction
favored marginal construction at $N{=}4$ after the $N{=}2$ null; the observed
contrast also matched it ($+0.035$, CI$_{95}$ $[+0.010,+0.061]$).
These two cells used verified update parity (200 and 222 updates per arm).
The third cell, a GSM8K dual-solver construction with an agreement bonus (share
$0.068$), used the same threshold rule and predicted a decisive marginal win.
It failed: $+0.010$, revised CI$_{95}$ $[-0.017,+0.037]$, 2/3 seeds,
200/200 updates. Both agents redundantly solve the same single-agent problem,
which limits the collaborative interpretation. We retain it in Table~3 of the main paper as an
exploratory registered cell and report its failed prediction. The threshold
rule therefore succeeds on one of two prospective cells: keyword-split
matches its prediction, whereas the cross-dataset GSM8K prediction fails
(1/2). The separate $N{=}4$ variance prediction succeeds (1/1).
The frozen threshold rule predicts a CI-decisive marginal win below share
$0.16$, and no CI-decisive marginal win at or above it (a null or a
joint-leaning outcome). A decisive marginal win above that threshold is a
counterexample; the original-rubric judge-reward result is one such
exploratory observation (Appendix~D). We retain the threshold only as an
unvalidated descriptive hypothesis, consistent with the frozen 1/2 outcome
mapping. Neither record validates an operational selection rule.
The prospective GSM8K plan specifies a base per-agent accuracy gate
$[0.15,0.85]$, and the 7B judging plan requires panel accuracy $\ge0.60$.
These specific gates should be distinguished from the post-hoc competence
interpretation of the initial campaigns.
Together with the two-point calibration, overlapping coupled-cell CIs, and
competence-dependence, this is why we keep the interaction-share threshold
descriptive rather than predictive: the matching cells provide bounded support
for the proposed mechanism, while the mixed prospective record and the
rubric-sensitive judge-reward result do not validate the threshold.

\begin{table*}[t]
\centering
\caption{\textbf{Cell inventory.} Frozen training pairs per construction and the
untrained reference score on the same held-out prompts. Sizes differ by task and
by reward filtering (a pair is kept only if the winner--loser gap is non-zero
after the construction's threshold); the role-based HumanEval cell is small by
construction, which is why the main text calls it illustrative.}
\label{tab:inventory}
\small
\begin{tabular}{lcccc}
\toprule
Cell & Joint & CF & Marginal & Base \\
\midrule
Summarization (split A) & 256 & 2276 & 512 & 0.665 \\
Summarization (split B) & 128 & 1163 & 256 & 0.719 \\
Reward-matched control ($T{=}1$) & 256 & 2309 & 512 & 0.704 \\
Joint labels + per-agent loss & 256 & --- & --- & 0.665 \\
Fresh split-B pool (all three arms) & 128 & 1120 & 256 & 0.670 \\
CoopHumanEval (code) & 50 & 252 & 67 & 0.545 \\
Role-based code (HumanEval) & 7 & 15 & 7 & 0.017 \\
UltraFeedback judging ($1.5$B$\times$4) & 236 & 3227 & 933 & 0.500 \\
UltraFeedback judging ($7$B$\times$2) & 194 & 1059 & 336 & 0.750 \\
Keyword-split summarization & 234 & 1769 & 461 & 0.175 \\
UltraFeedback judging ($7$B$\times$4) & 222 & 2053 & 701 & 0.771 \\
GSM8K dual-solver (registered exploratory) & 215 & 1134 & 379 & 0.573 \\
LLM-judged non-additive reward & 126 & 974 & 246 & --- \\
\bottomrule
\end{tabular}
\end{table*}

\textbf{Uniform analysis.}
Revised training contrasts average the paired seed differences within each
prompt and bootstrap those prompt means 10k times (RNG seed 0). These
pointwise intervals condition on the checkpoints; they do not estimate
training-randomness uncertainty. This updates the original pooled
seed--prompt-row bootstrap. The six-seed A sensitivity resamples seeds and
prompts as crossed units, using each prompt draw across the sampled seeds.
The pre-specified estimator analysis retains its prompt-level protocol.
The human and single-checkpoint judge studies also resample prompts.
Saved per-run records reproduce the revised numbers; source-specific
resampling and conditional interpretations are stated with each table.
The release preserves the stated pre-execution plans together with dated
amendments, scored outcomes, and hashes for integrity checks. The October
reviewer-response additions include the loss control, staleness measurement,
T/common-draw diagnostics, total-query control, extra seeds, content
evaluations, and judge-reward cell. These additions are distinguished from
the original registered campaign rather than described as original results.

\section{Reproducibility}
\label{app:repro}
All datasets are frozen artifacts constructed once from reference policies; training never queries the reward.
The main text reports this point to clarify the offline comparison; the appendix gives the artifact inventory.
The artifact contains construction/training code, available frozen datasets,
per-seed and per-prompt records, gate rules and outcomes, and analysis plans
with correction logs. The original split-A dataset is archived, but some
original constructions, including the original split-B pool, are missing.
Their JSON summaries permit statistical verification; regenerating rollouts
does not reproduce the exact original training artifact. The reconstructed B
null illustrates this distinction. The corrected construction sensitivity
uses existing evaluations after removing overlapping training prompts; no new
GPU training or human annotations were collected for this correction.

\textbf{Compute.} Hardware, elapsed time, and realized updates are reported in
the available per-run records. The original campaign summary estimated about
57 GPU-hours including pilots and evaluation; that historical estimate is not
an audited total for the later controls, extra seeds, and judge-reward
extension. The latter construction alone took about 2 GPU-hours on a 24\,GB
card. We do not infer total compute parity from matched optimizer steps.

\textbf{Code and Datasets.} Our code and the datasets used in our experiments are all
open-sourced and available online: \url{https://github.com/zedyelllion/Marginal-DPO-for-MAS}.